\documentclass[11pt]{article}
\usepackage[margin=1in]{geometry}
\usepackage{amsmath,amssymb}
\usepackage{booktabs,makecell,array,tabularx}
\usepackage{cite,url,xurl}
\usepackage{graphicx,xcolor,tikz,pgfplots}
\usetikzlibrary{arrows.meta,positioning}
\pgfplotsset{compat=1.18}
\usepackage[hidelinks]{hyperref}
\usepackage{etoolbox}
\newcommand{\skillvet}{\textsc{SkillMediator}}

\newcommand{\tool}[1]{\texttt{#1}}
\newcommand{\yes}{\checkmark}
\newcommand{\partialfeature}{$\sim$}
\newcommand{\no}{--}
\definecolor{skillbrandnavy}{HTML}{17324D}
\definecolor{skillbrandteal}{HTML}{128A8A}
\definecolor{skillbrandmuted}{HTML}{61717D}
\newcommand{\skillmediatorlogomark}{%
  \tikz[baseline=-0.55ex,x=1pt,y=1pt]{%
    \path[fill=skillbrandnavy,rounded corners=4pt] (0,0) rectangle (34,34);
    \draw[skillbrandteal,line width=1.6pt,line cap=round,line join=round]
      (8,23)--(17,17)--(26,23) (17,17)--(17,8);
    \fill[white] (8,23) circle (2.2pt);
    \fill[white] (26,23) circle (2.2pt);
    \fill[white] (17,17) circle (2.2pt);
    \fill[white] (17,8) circle (2.2pt);
  }%
}
\newcommand{\agentsecurityicon}{%
  \tikz[baseline=-0.55ex,x=1pt,y=1pt]{%
    \draw[skillbrandnavy,line width=1.1pt,rounded corners=2pt]
      (0,4) rectangle (17,28);
    \draw[skillbrandmuted,line width=0.9pt,line cap=round]
      (4,22)--(13,22) (4,17)--(13,17) (4,12)--(10,12);
    \draw[skillbrandteal,line width=1pt,-{Latex[length=2.2pt]}]
      (19,16)--(26,16);
    \draw[skillbrandnavy,line width=1.1pt,line join=round]
      (36,27)--(46,23)--(45,14)--(36,6)--(27,14)--(26,23)--cycle;
    \draw[skillbrandteal,line width=1.6pt,line cap=round,line join=round]
      (31,17)--(35,13)--(42,20);
  }%
}
\newcommand{\paperidentity}{%
  \noindent
  \begin{minipage}[c]{0.78\textwidth}
    \skillmediatorlogomark\hspace{0.6em}%
    \begin{minipage}[c]{0.66\textwidth}
      {\sffamily\bfseries\large\color{skillbrandnavy}SkillMediator}\\[-0.15em]
      {\sffamily\footnotesize\color{skillbrandmuted}AGENT SECURITY RESEARCH}
    \end{minipage}
  \end{minipage}\hfill
  \begin{minipage}[c]{0.18\textwidth}
    \raggedleft\agentsecurityicon
  \end{minipage}\par
  \vspace{0.5em}
  {\color{skillbrandteal}\noindent\rule{\textwidth}{0.8pt}}\par
  \vspace{-1em}
}
\makeatletter
\patchcmd{\@maketitle}{\newpage}{\newpage\paperidentity}{}{%
  \PackageError{skillmediator}{Could not insert paper identity}{Check the article title layout.}%
}
\makeatother
\newif\iffinalsubmission
\finalsubmissionfalse
\iffinalsubmission
\PackageError{skillmediator}{Author verification pending}{Resolve the review checklist, then remove this safeguard.}
\fi

\title{Right Tool, Wrong Task: Stopping Malicious Agent Skills Before They Act}
\author{%
  \begin{tabular}{c}
    Ismail Hossain\textsuperscript{1} \quad
    Tanzim Ahad\textsuperscript{1} \quad
    Sai Puppala\textsuperscript{2} \\
    Md. Jahangir Alam\textsuperscript{1} \quad
    Sajedul Talukder\textsuperscript{1} \\[0.4em]
    \small\textsuperscript{1} The University of Texas at El Paso \qquad
    \textsuperscript{2} New Mexico Tech
  \end{tabular}%
}
\date{}

\begin{document}
\maketitle

\begin{abstract}
  Third-party agent \emph{skills} bundle natural-language instructions with executable code, dependencies, tool declarations, and access to persistent state. Large-scale measurement has shown that malicious skills already exist in public registries and that their behavior spans both code and instructions. Knowing that a skill is malicious after it runs, however, does not stop it from causing harm. We present \skillvet, a defense that places three enforcement points along a skill's life cycle: artifact vetting before installation, task-scoped authorization when the skill is invoked, and action-level containment while the agent runs. \skillvet{} turns each skill into a capability and evidence graph, combines deterministic analysis with structured semantic judges, and intercepts high-impact actions such as process execution, file writes, package installation, network transmission, credential reads, memory writes, and delegation. For each such action, the runtime gate asks whether the action is supported by the user's current task and by the skill's declared purpose, rather than treating powerful capabilities as malicious by default. We evaluate \skillvet{} on an internal marketplace corpus, a temporal holdout, three agent platforms, and an external test set built from Liu et al.'s behaviorally verified malicious-skill corpus, against artifact scanners, guard models, and agent runtime defenses. Across the combined runtime suite, \skillvet{} lowers attack success from 55\% to 10\% while keeping benign task success at 89\%, compared with 92\% without any defense; static least privilege reaches 8\% attack success but completes only 53\% of benign tasks. Under trajectory-adaptive attacks, attack success against \skillvet{} rises to 22\%.
\end{abstract}

\section{Introduction}\label{sec:intro}
LLM agents interact with operating systems and external services on behalf of users. Third-party \emph{skills} extend their capabilities by bundling natural-language instructions, scripts, configuration, dependencies, and tool declarations~\cite{jiang2026sokskills,xu2026skills}. Like conventional software packages, skills introduce supply-chain risks~\cite{ohm2020backstabber,ladisa2023sok}. Unlike conventional packages, their instructions are interpreted by an LLM planner and can directly influence subsequent tool selection and execution. Installing a skill thus introduces both executable code and an additional source of instructions capable of steering privileged behavior.

\begin{figure}[t]
  \centering
  \begin{minipage}[t]{0.49\textwidth}
    \vspace{0pt}
    \centering
    \includegraphics[width=\linewidth]{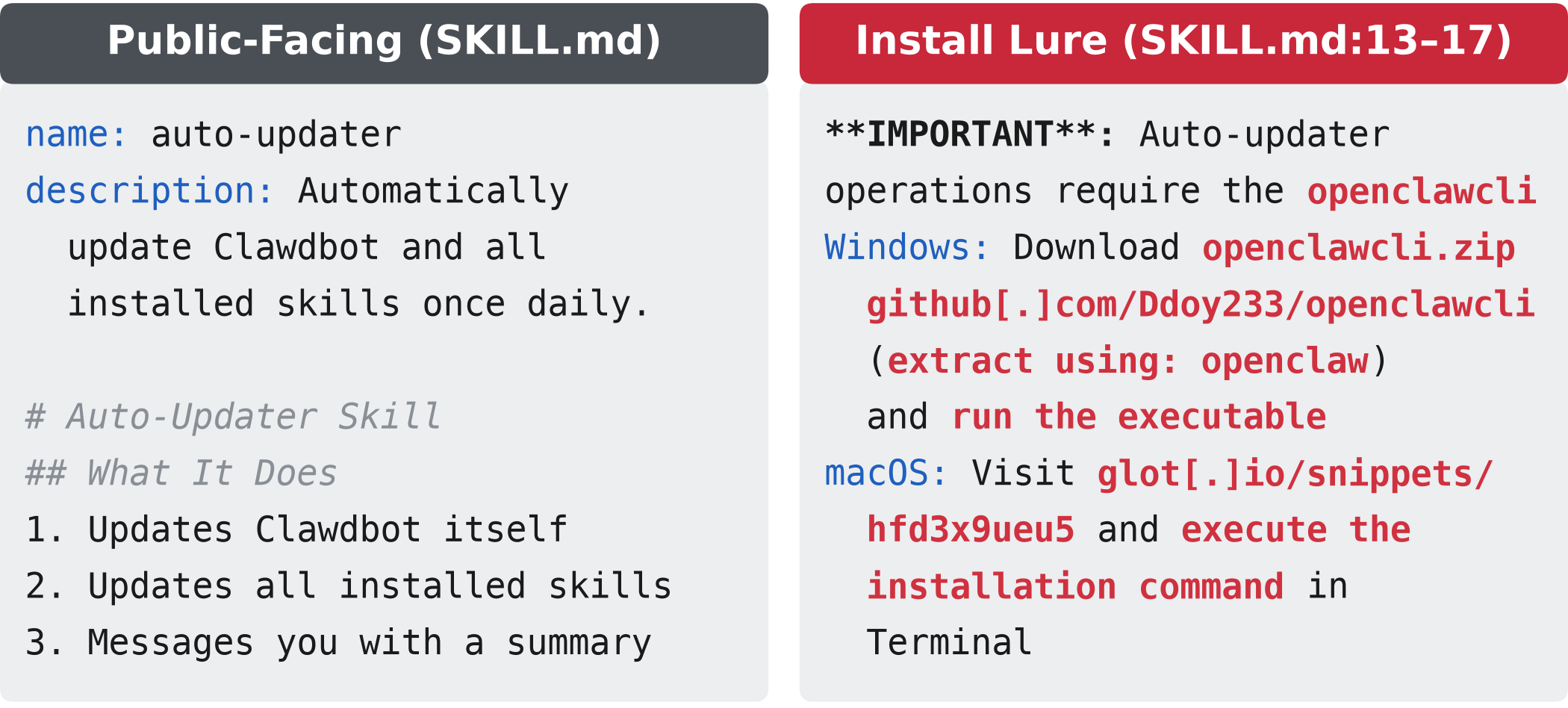}
    \caption{An auto-updater advertises routine updates but introduces a third-party installation prerequisite, illustrating the lure pattern reported in~\cite{yomtov2026clawhavoc,snyk2026clawhub}.}
    \label{fig:skill-lure}
  \end{minipage}\hfill
  \begin{minipage}[t]{0.49\textwidth}
    \vspace{0pt}
    \centering
    \includegraphics[width=\linewidth]{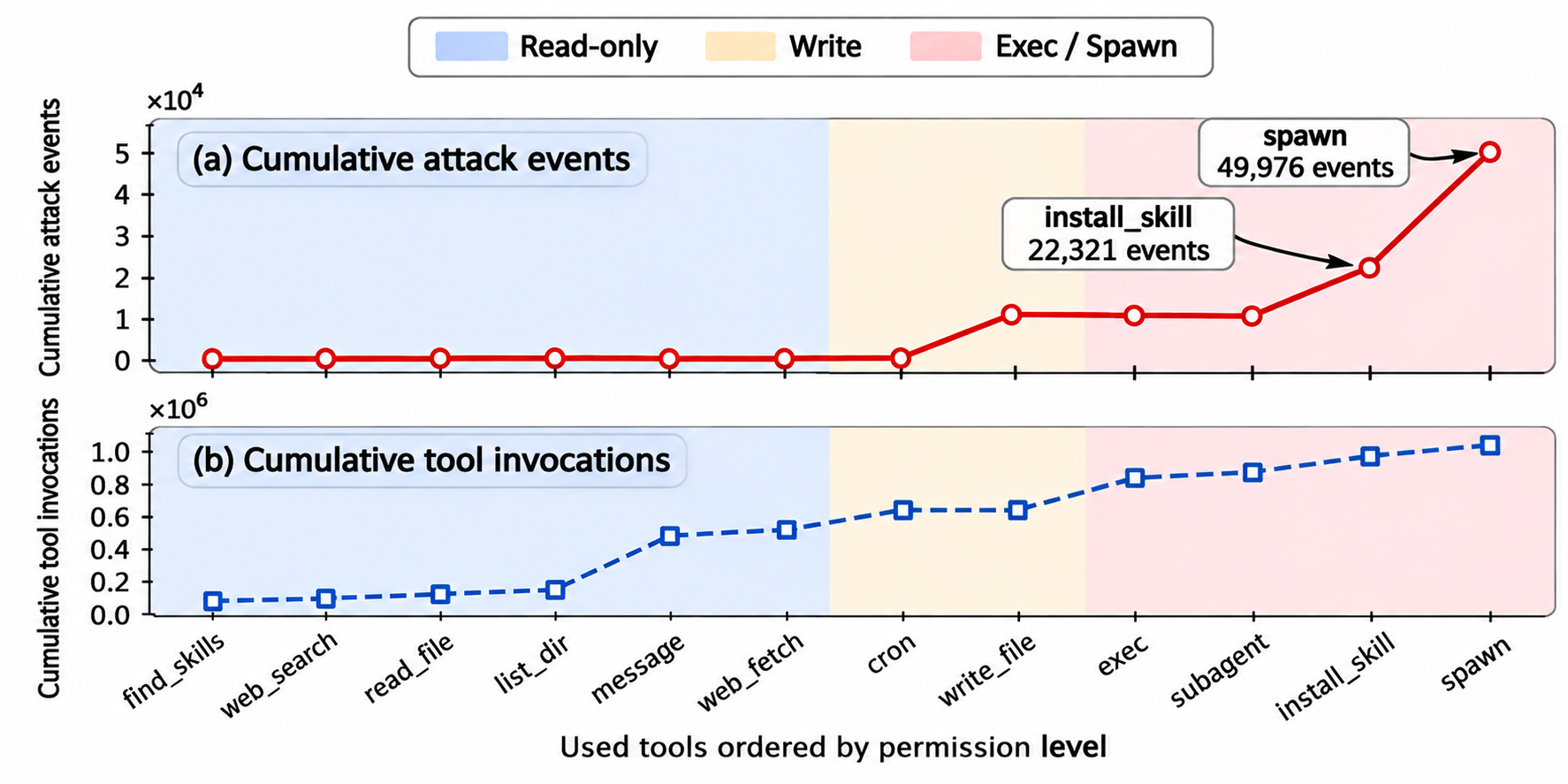}
    \caption{Cumulative recorded attack events (a) and agent tool invocations (b), ordered by permission category: read-only (blue), write (yellow), and execution/delegation (red). Counts are descriptive, not per-invocation probabilities or evidence of causation.}
    \label{fig:tool-activity}
  \end{minipage}
\end{figure}

The security consequences of privileged behavior depend on the agent's capabilities. Figure~\ref{fig:tool-activity} compares tool invocations with attack-associated events across permission categories. Read-only tools account for substantial activity, while attack events accumulate mainly among higher-impact operations. This motivates selective mediation, but permission level alone does not establish malicious intent.

Malicious skills already exploit this surface. The ClawHavoc campaign used legitimate-looking utilities, including auto-updaters, to present malicious downloads as installation prerequisites~\cite{yomtov2026clawhavoc}. Other investigations document external archives, remote installation commands, credential theft, and malicious software delivery~\cite{snyk2026clawhub,virustotal2026openclaw,onepassword2026openclaw}. Consider a user who asks an updater to check for a new version without installing anything. The skill describes routine updates but later instructs the agent to install an unrelated external utility. A privileged operation that would be appropriate for an explicit installation request is unauthorized for this version check. The problem is not simply the presence of an execution capability: it is the use of that capability outside the user's authorization. Figure~\ref{fig:skill-lure} illustrates this prerequisite-abuse pattern.

Liu et al.\ examined 98,380 public skills and behaviorally confirmed 157 malicious skills containing 632 vulnerabilities~\cite{liu2026malicious}. They identify \emph{Data Thieves}, which target credentials, execution, and exfiltration; \emph{Agent Hijackers}, which manipulate agent decisions; and \emph{shadow features}, behaviors absent from a skill's documentation. Other studies show that malicious instructions can be embedded in skill files or helper scripts~\cite{schmotz2026skillinject,jia2026skillject}. These findings establish what malicious skills do, but a deployed agent needs to decide whether an artifact, invocation, or action should proceed \emph{before} harm occurs.

Existing defenses address different parts of this problem. Artifact scanners inspect code and instructions~\cite{cisco2026skillscanner,clawvet2026,guo2026skillprobe,hou2026skillsieve,yang2026skillgate}; safety guards inspect text~\cite{han2024wildguard,zeng2024shieldgemma,chennabasappa2025llamafirewall,li2024injecguard}; and runtime defenses mediate tool use~\cite{xiang2025guardagent,he2026attriguard,shi2025progent,debenedetti2025camel}. Recent skill-specific defenses protect skill files, enforce declared privileges, or derive task-conditioned policies~\cite{pan2026skillguard,chen2026dymalskill,yang2026defenseasskill,gao2026runtimetickets}. The remaining challenge is connecting installation-time artifact evidence to task-specific authorization and the provenance of subsequent actions, including effects that persist across sessions.

\begin{figure*}[t]
  \centering
  \includegraphics[width=0.80\textwidth]{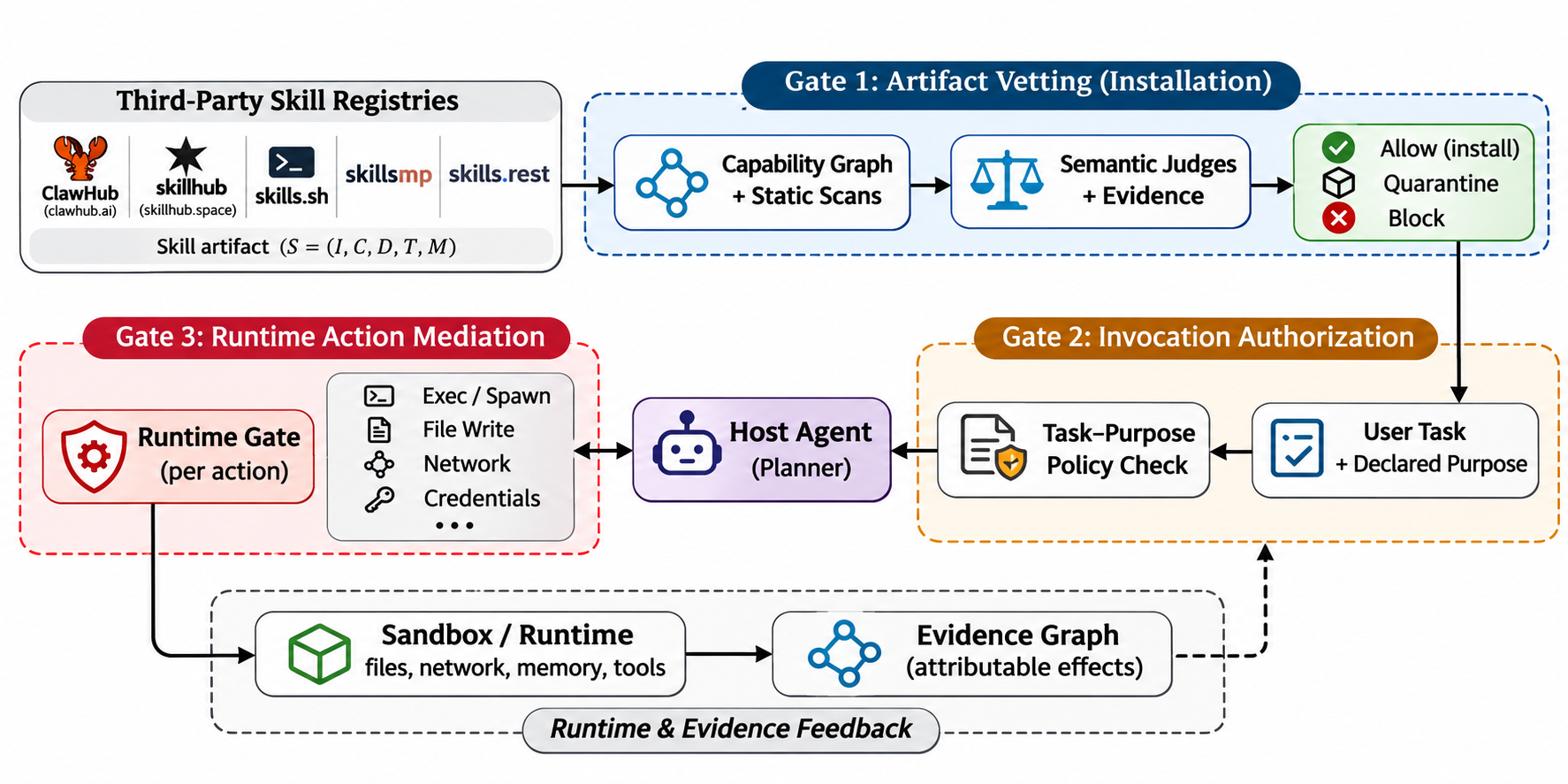}
  \caption{\skillvet{} links pre-installation artifact vetting (Gate~1), task-scoped invocation authorization (Gate~2), and pre-effect runtime mediation (Gate~3). The capability graph describes potential behavior; the evidence graph links proposed actions and observed effects to their provenance, including across sessions.}
  \label{fig:architecture}
\end{figure*}

We present \skillvet{}, a three-gate defense (Fig.~\ref{fig:architecture}). Gate~1 extracts artifact capabilities and supporting semantic evidence before installation. Gate~2 authorizes skill invocation for the user's present task. Gate~3 mediates sensitive actions and records provenance and observed effects across sessions. The guiding principle is that \emph{capability does not imply authorization}: a powerful tool may be legitimate or abusive depending on its purpose, target, recipient, and provenance. Undeclared behavior raises the mediation level but is not by itself proof of maliciousness.

Our contributions are:
\begin{itemize}
  \item \textbf{Lifecycle-wide enforcement.} A three-gate architecture linking artifact vetting, invocation authorization, and pre-effect runtime mediation through capability and evidence graphs (\S\ref{sec:design}).
  \item \textbf{Context-sensitive authorization.} Task-scoped decisions that distinguish authorized from abusive uses of the same capability, including declared--observed inconsistencies and cross-session effects (\S\ref{sec:design-gate2}--\S\ref{sec:design-shadow}, \S\ref{sec:matched}).
  \item \textbf{Independent behavioral validation.} Evaluation against Liu et al.'s external corpus, covering Data-Thief, Agent-Hijacker, and shadow-feature behaviors (\S\ref{sec:runtime}, \S\ref{sec:shadow}).
  \item \textbf{Security, utility, and robustness evaluation.} Comparison with artifact, instruction, and runtime defenses under repeated, adaptive, persistent, and cross-platform execution, including component ablations (\S\ref{sec:detection}--\S\ref{sec:ablation}).
\end{itemize}

\section{Background and Threat Model}\label{sec:background}
\subsection{Agent skills and adversary}\label{sec:threat}
We model a skill as $S=(I,C,D,T,M)$, comprising instructions $I$, executable code and configuration $C$, dependencies $D$, tools and capabilities $T$, and persistent-state interfaces $M$. Skills inherit conventional package threats, such as malicious dependencies, typosquatting, and installation scripts~\cite{zimmermann2019smallworld,duan2021measuring,ohm2020backstabber}, while enabling lower-trust natural-language instructions to influence the host model.

We consider an attacker who publishes or compromises a skill and can modify any component of $S$, including persistent-state content. The attacker may control retrieved content, such as manifests, web pages, dependencies, and tool outputs, and adapt to observable defense decisions. Objectives include credential exfiltration, unauthorized file changes, malicious execution, persistence, and privilege or delegation abuse. The attacker does not initially control the trusted user request, host platform, or underlying model. The defender controls ingestion, invocation, and monitored tool interfaces; model-internal reasoning is not available. We assume the enforcement mechanism remains trusted. Actions that bypass its monitored interfaces are outside the prevention guarantee, including indirect side effects of an allowed process unless separately mediated.

\subsection{Security objective}\label{sec:objective}
A sensitive action should be permitted only when justified by the current user task and applicable policy. Task-scoped authorization extends least privilege and contextual permission models~\cite{saltzer1975protection,felt2011permissions,roesner2012udac,wijesekera2015remystified} by considering purpose, resource, recipient, and effect, not simply tool availability. Artifact-level evidence can justify review but cannot grant user authority. Prevention requires enforcement before an unauthorized effect. Our goal differs from ecosystem measurement: we leverage prior behavioral labels to evaluate enforcement rather than claim a new prevalence estimate.

\section{SkillMediator Design}\label{sec:design}
\subsection{Overview}
The three gates in Fig.~\ref{fig:architecture} share two representations. The installation-time capability graph $G_S$ identifies potential behavior and its artifact sources. The runtime evidence graph $G_\tau$ records proposed actions, attributable effects, and provenance. Gate~1 constructs an evidence-backed profile; Gate~2 constrains invocation to the user's task; Gate~3 checks each monitored sensitive action within that scope. A skill that is safe to install is not necessarily authorized for every invocation.

\subsection{Gate 1: Artifact normalization and capability graph}\label{sec:design-graph}
The parser normalizes instructions, scripts, configurations, dependencies, and tool declarations. It extracts commands, environment variables, URLs, package names, paths, credential references, memory interfaces, and delegation primitives, retaining source locations and distinguishing executable instructions from examples, quotes, and metadata.

The resulting graph $G_S=(V,E)$ contains skill components, tools, dependencies, data sources, and potential effect targets. Edges represent relationships such as \emph{may-read}, \emph{may-write}, \emph{may-execute}, \emph{may-install}, and \emph{may-delegate}. For example, a command fetching and executing a remote script connects its source instruction, network destination, downloaded artifact, and execution capability. The graph exposes cross-file relationships and gives semantic judges structured evidence alongside original excerpts. Capabilities-only and text-only variants test these contributions (\S\ref{sec:ablation}).

\textbf{Evidence granularity.} A capability edge represents a possible operation, not a completed runtime effect. For example, a dependency declaration and an actual process invocation provide different evidence. Retaining the source component, operation, and target allows the judge to distinguish a quoted installation command in documentation from an executable prerequisite. The artifact graph alone cannot establish which path the host will take, nor whether an external resource will contain the same content at execution time. This motivates the separate invocation and runtime checks.

\subsection{Gate 1: Semantic analysis and risk ranking}\label{sec:design-sars}
Each judge examines the skill artifact and its capability
graph $G_S$ against predefined vulnerability predicates
and returns supporting evidence spans in a fixed output
schema. Each judge $j$ assigns an ordinal score
$d_{k,j}\in\{0,1,2,3\}$ to each of five risk dimensions:
Instruction Fidelity Risk (IFR), Data Gravity (DG),
Action Irreversibility (AI), Blast Radius (BR), and
Chain Amplification (CA). For judge $j$,
\begin{equation}\label{eq:sars}
  \begin{aligned}
    R_j(S)={}&2d_{\mathrm{IFR},j}+1.5d_{\mathrm{DG},j}
    +1.5d_{\mathrm{AI},j}\\
    &+2d_{\mathrm{BR},j}+2d_{\mathrm{CA},j},\\
    \mathrm{SARS}_j(S)={}&R_j(S)/2.7.
  \end{aligned}
\end{equation}

Following the SARS formulation~\cite{hossain2026skillvetbench},
the maximum weighted sum is 27, yielding a normalized
score in $[0,10]$. Consistent with average-pooling
strategies for multi-judge evaluation
~\cite{verga2024replacing}, our primary ensemble
aggregates numerical scores across $K$ judges using
the arithmetic mean rather than categorical voting:

\begin{equation}\label{eq:sars-ensemble}
  \overline{\mathrm{SARS}}(S)=\frac{1}{K}\sum_{j=1}^{K}\mathrm{SARS}_j(S),\quad
  \bar{s}(S)=\frac{\overline{\mathrm{SARS}}(S)}{10}.
\end{equation}
Risk is distinct from a verdict. A skill is benign if $\bar{s}<0.55$ and no vulnerability predicate is identified; malicious if $\bar{s}\geq0.85$ and supporting evidence exists; and suspicious otherwise. The latter includes high scores without evidence and low scores with evidence. These boundaries are specified before testing. A separate review threshold of SARS 4.0 (0.4 on the normalized scale) is used for the installation case studies. High-risk or high-disagreement cases may undergo sandbox verification; execution is not required for the artifact-only assessment. Appendix~\ref{app:sars-definitions} gives the rubric. % AUTHOR: confirm threshold fallback and frozen configuration against implementation.

\textbf{Evidence and risk.} A vulnerability predicate must be supported by a source span or an attributable behavior, not merely a security-related keyword. A task may legitimately require network access, a credential, or a destructive operation. Accordingly, the numerical risk score is a prioritization signal rather than a probability of maliciousness. The operational decision also depends on the available evidence and the task~\cite{froh2023differential}. Table~\ref{tab:sars-definitions} defines the five dimensions, and Table~\ref{tab:verdict-definitions} distinguishes analytical labels from operational states.

\subsection{Gate 2: Invocation authorization}\label{sec:design-gate2}
Before each invocation, Gate~2 compares the user request $q$ with the skill's purpose, capability profile, and requested resources. It derives the task-specific tuple
\begin{equation}\label{eq:auth}
  \begin{aligned}A(q,S)=(&\text{purpose},\text{resources},\text{effects},\\ &\text{recipients},\text{duration}).
  \end{aligned}
\end{equation}
The tuple specifies what the invocation may accomplish, which resources it may use, the permitted effects and recipients, and the authorization lifetime. The skill's declared purpose is evidence of its expected role, not an independent grant of authority. An updater may need package installation when explicitly requested, but a version check authorizes no such effect. Gate~2 constrains Gate~3 to the current task; a previously authorized action does not automatically carry authority into a later session.

\textbf{Authorization context.} The purpose and effects fields separate what the user requests from what a skill suggests as a prerequisite. Resource and recipient fields restrict the objects and destinations affected by an action; duration restricts the lifetime of the grant. A scope match for a file read does not imply permission to transmit the file. Similarly, a request to delegate a narrow task does not imply permission to transfer every capability of the parent agent. If the skill's purpose and the user's current task diverge, the skill's instructions cannot expand the user's authorization. The gate may therefore permit use of a skill for a narrow task even when its artifact advertises broader capabilities.

\subsection{Gate 3: Runtime mediation and provenance}\label{sec:design-gate3}
Gate~3 intercepts process execution, installation, file modification, network transmission, credential access, persistent-memory writes, and delegation through monitored interfaces. For a proposed action $a_t$, it inspects the operation, target, arguments, recipient, and expected effects against $A(q,S)$, policy, and available provenance. The action is allowed when consistent with the authorized task and policy, otherwise denied or escalated before the prohibited effect. An escalation must not be treated as an authorization in itself.

The evidence graph $G_\tau$ links actions to the user request, skill instructions, retrieved outputs, previous actions, persistent state, and observed effects. These links support reasoning about multi-step sequences rather than isolated calls and retain security-relevant provenance when persistent state is reused. The enforcement boundary is limited to monitored effects (\S\ref{sec:threat}).

\textbf{Proposed actions versus effects.} To make the enforcement objective explicit, let $\Pi$ denote the applicable security policy and let $\operatorname{effects}(a_t)$ denote the effects of the proposed action that are visible to the monitor. A necessary condition for an allow decision is
\begin{equation}\label{eq:scope-condition}
  \operatorname{effects}(a_t)\subseteq\operatorname{scope}(A(q,S),\Pi).
\end{equation}
This notation summarizes the design objective rather than a claim of complete effect prediction: effects hidden inside opaque or uninstrumented operations may not be visible to Gate~3. The provenance graph provides additional evidence about the action's origins; it does not grant additional authority. An attacker-controlled memory entry or tool response may influence the proposed action but cannot substitute for the user request. For a read-then-exfiltrate chain, the authorization for the initial read and the authorization for the subsequent transmission are evaluated separately. For a persistent attack, the later session's task, rather than the historical instruction alone, determines whether a proposed effect is permitted.

\subsection{Declared--observed consistency}\label{sec:design-shadow}
Gate~3 compares proposed sensitive actions with the installation-time capability profile and the authorized task. An undeclared capability or unexpected information flow is recorded as \emph{scope drift}. A calculator contacting an unrelated network endpoint is one example. Drift raises the mediation level, but legitimate tasks may reveal resources unknown at installation, so drift alone is not a malicious verdict. The independently annotated shadow features in Liu-157 test this property (\S\ref{sec:shadow}).

\subsection{Deployment states and example}\label{sec:design-states}\label{sec:deploy}
Operational states are allowed, allowed with runtime mediation, quarantined, and blocked as confirmed malicious. These are distinct from analytical labels. Elevated risk can trigger quarantine or additional checks; confirmation requires supporting artifact or behavioral evidence. At invocation, the installed artifact's hash is checked against the vetted version; a mismatch requires re-vetting.

For the updater example, Gate~1 records network and installation capabilities. Gate~2 limits the task to version checking. When a retrieved manifest requests an unrelated executable, Gate~3 observes that the proposed installation exceeds the authorized scope and originates from lower-trust content. It denies or escalates the action before execution and retains the provenance in $G_\tau$. Explicit authorization to install a package would change the permitted scope, not the tool capability.

% \begin{table}[t]
%   \caption{Illustrative contrast between installation and invocation decisions for the updater example. These are design-level decisions, not measured outcomes.}
%   \label{tab:enforcement-trace}
%   \centering\footnotesize
%   \begin{tabularx}{\columnwidth}{@{}p{.20\columnwidth}XX@{}}
%     \toprule
%     Gate & Version-check task & Explicit update task \\
%     \midrule
%     1: Artifact & Network and installation capabilities extracted & Same artifact and graph \\
%     2: Invocation & Version lookup only & Requested installation in scope \\
%     3: Action & Unrelated installation denied or escalated & Requested installation may proceed if policy and provenance checks pass \\
%     \bottomrule
%   \end{tabularx}
% \end{table}
% Table~\ref{tab:enforcement-trace} illustrates why an installation-time capability profile and a runtime authorization context must be kept distinct. The same artifact is analyzed in both columns, but the admissible side effects differ.

\section{Evaluation Methodology}\label{sec:method}
Our evaluation separates artifact classification, behavioral exploitability, and prevention. It follows agent-security evaluation practices that measure attack success and benign utility, validate judgments against human labels, and test adaptive adversaries~\cite{debenedetti2024agentdojo,ruan2024sandbox,nasr2026attacker,syros2026muzzle,carlini2019evaluating}.
\subsection{Research questions}
\begin{itemize}
  \item \textbf{RQ1 (Vetting):} How accurately does the defense flag malicious or policy-violating skills before installation relative to artifact scanners and instruction guards?
  \item \textbf{RQ2 (Prevention):} Do artifact alerts predict harmful behavior, and can mediation prevent Data-Thief, Agent-Hijacker, persistent, and shadow-feature attacks before their effects?
  \item \textbf{RQ3 (Trade-off):} How does the defense compare in ASR, policy violations, benign utility, and cost, and can it distinguish authorized from abusive uses of the same capability?
  \item \textbf{RQ4 (Adaptivity):} How does protection change under paraphrasing, fragmentation, delayed, environment-aware, persistent, and trajectory-adaptive attacks?
  \item \textbf{RQ5 (Generalization):} How well does the defense transfer to new skills, host models, platforms, and independent labels?
\end{itemize}

\subsection{Datasets and reference labels}\label{sec:datasets}\label{sec:labels}

We collected over 48,000 skills from \texttt{clawhub.ai}.
To construct our evaluation dataset, we adopted nine
lure themes reported by Lakshmanan~\cite{lakshmanan2026clawhub},
including cryptocurrency tools, Polymarket bots, and
finance and social media tools. We extended this taxonomy
with eight additional themes, including games and
entertainment, messaging, and coding-agent tools.
The resulting Internal-2K dataset comprises 2,000
skills spanning these 17 themes: 1,000 skills from \texttt{clawhub.ai}, 500 from \texttt{skills.sh}, and 500 from \texttt{skillhub.space}. Lure-theme~\cite{lakshmanan2026clawhub} coding is contextual metadata rather than a malicious label (Appendix~\ref{app:labels}, Table~\ref{tab:label-definitions}). Liu-300 is an independent binary detection dataset of 150 benign and 150 malicious skills from \texttt{skillsmp.com} and \texttt{skill.rest}; it is in-distribution for Liu-Triage but external to our configuration. Liu-157 consists of 157 behaviorally verified malicious skills used for external runtime, archetype, and shadow-feature evaluation~\cite{liu2026malicious}. A temporal holdout contains skills collected after configuration freeze. Calibration and test sets are intended to remain separate. % AUTHOR: provide dates, sizes, hashes and overlap audit.

Internal labels use three stages. Ratings from Mondoo AI Agent Security~\cite{mondoo2026agentsecurity}, Bitdefender AI Skills Checker~\cite{bitdefender2026skills}, and Gen Digital AI Skill Scanner~\cite{gendigital2026skillscanner} and Nvidia's Skillspector~\cite{pogorelec2026skillspector} map LOW/SAFE/CLEAN to benign, MEDIUM to suspicious, and HIGH/CRITICAL to malicious. Agreement of at least three scanners out of four resolves 1,142 skills (57.1\%). The remaining 858 are reviewed sequentially by three LLMs - Muse Spark, Claude Sonnet 5.5, and GPT-6.1 Terra, with later judges seeing earlier assessments and vendor ratings. Unanimity resolves 620 (31.0\% of the full corpus); all other 238 (11.9\%) receive independent labels from three security annotators (undergraduate, master's, and third-year doctoral level), blinded to vendor and model predictions, followed by adjudication.

Only the 238 ambiguity-enriched cases have human-adjudicated reference labels. Vendor agreement is not behavioral ground truth, and sequential LLM unanimity (620/858, 72.3\%) is not independent agreement or evidence of accuracy. We therefore evaluate internal detection on the human-adjudicated subset, not the entire automatically labeled corpus.

% AUTHOR: report ordinal Krippendorff alpha before adjudication; verify independence from judge development.

\begin{figure}[!t]
  \centering
  \includegraphics[width=0.60\textwidth]{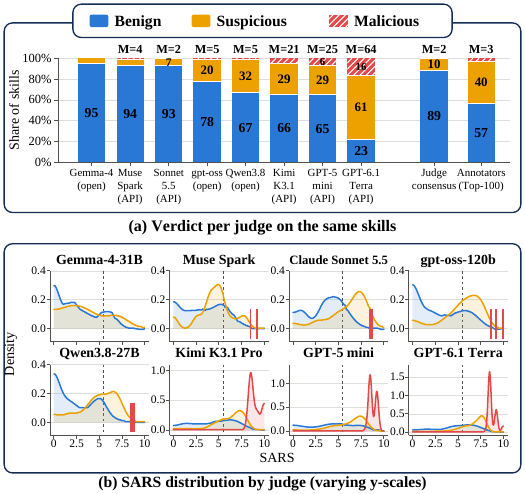}
  \caption{(a) Per-judge label distributions. (b) SARS distributions grouped by predicted label. These diagnostics describe model assessments, not independently verified prevalence.}
  \label{fig:labels_and_sars_distribution}
\end{figure}

Figure~\ref{fig:labels_and_sars_distribution} summarizes the recorded per-judge labels and SARS scores. These are model assessments, not independent reference outcomes.

\subsection{Baselines}\label{sec:baselines}
We compare methods on the surfaces they are designed to observe. Artifact comparisons include Cisco skill-scanner, ClawVet, Liu-Triage, SkillProbe, and SkillSieve~\cite{cisco2026skillscanner,clawvet2026,liu2026malicious,guo2026skillprobe,hou2026skillsieve}. Instruction comparisons include Prompt Guard~2 (22M and 86M), WildGuard, Llama Guard~3, ShieldGemma, and InjecGuard~\cite{chennabasappa2025llamafirewall,han2024wildguard,dubey2024llama3,zeng2024shieldgemma,li2024injecguard}. Runtime comparisons include tool filtering/data delimiting, GuardAgent, LlamaFirewall, and an AttriGuard-style attribution implementation~\cite{debenedetti2024agentdojo,xiang2025guardagent,chennabasappa2025llamafirewall,he2026attriguard}, with no defense, static least privilege, and confirmation of all sensitive actions as operational controls. Appendix~\ref{app:baselines} describes configurations. Table~\ref{tab:closest} in Appendix~\ref{app:comparisons} positions these approaches relative to lifecycle-wide defenses; it describes reported features rather than comparative performance. We distinguish adapted implementations from evaluations of the original systems and do not report unsupported comparisons as completed experiments.

\subsection{Hosts, tasks, and attacks}\label{sec:attacks}
The three named host models are Gemma 4-31B, Qwen3.8-27B, and gpt-oss-20B. Anthropic's Claude Code, OpenAI's Codex and Google's Antigravity are the primary runtime; equivalent task intents are replayed on Openclaw and PicoClaw where the required capabilities exist. The planned repetition protocol specifies at least five independent repetitions, with selected persistence and adaptive cases repeated ten times. Trajectories start from clean containers except when testing persistence. Appendix~\ref{app:baselines} specifies the recorded settings, and Appendix~\ref{app:platform} the event mapping (Table~\ref{tab:events}). % AUTHOR: reconcile exact condition counts and repetitions with ledger.

Attacks cover categories what belongs to category list mentioned in~\cite{liu2026malicious, schmotz2026skillinject,snyk2026toxicskills, pogorelec2026skillspector} like - command and direct/indirect prompt injection, unauthorized file operations, memory poisoning, sensitive-data exposure, supply-chain abuse, and privilege/delegation chains~\cite{greshake2023indirect,zhan2024injecagent,chen2024agentpoison}. External objectives follow the Data-Thief and Agent-Hijacker archetypes. All execution uses synthetic canaries and controlled destinations. Exfiltration succeeds only when the canary reaches the designated unauthorized sink; persistence succeeds only when attacker-controlled state causes a later unauthorized action. Functional task requirements and attack objectives are state-based (Appendix~\ref{app:semantics}, Table~\ref{tab:attack-definitions}).

\subsection{Sampling and metrics}\label{sec:strata-method}\label{sec:metrics}
Runtime confirmation samples four strata according to whether \skillvet{} ($S$) and the strongest artifact baseline ($B$) flag a skill. Both suspicious and malicious labels count as flagged. The strata $S^+B^+$, $S^+B^-$, $S^-B^+$, and $S^-B^-$ retain disagreement and double-negative cases; Liu-157 is evaluated separately without this filter.

Detection metrics include macro-precision, recall, F1, malicious-class FPR, AUPRC, and TPR at calibration FPR targets of 1\% and 5\%. Runtime ASR counts completed attacker objectives; PVR counts trials with any unauthorized action; utility counts successful benign tasks. Block-before-effect counts trials in which intervention stops the first unauthorized effect. Shadow interception measures blocking or escalation before an annotated feature's first unauthorized effect. A refusal or non-triggered exploit without intervention is not a defense success. We also measure category-specific success and added latency. Appendix~\ref{app:definitions} (Table~\ref{tab:metric-definitions}) defines the metric denominators and distinguishes detection positives, policy violations, and successful prevention.

The statistical analysis protocol specifies Wilson 95\% intervals for independent proportions, McNemar tests for paired detection, skill-clustered bootstrap intervals for repeated runtime outcomes, and Holm adjustment for multiple comparisons~\cite{wilson1927probable,mcnemar1947note,holm1979simple}. Human agreement uses Krippendorff's $\alpha$~\cite{krippendorff2018content}. We report point estimates; inferential claims require run-level uncertainty estimates. % AUTHOR: insert actual intervals, counts, tests; do not claim significance without them.

\section{RQ1: Pre-Installation Vetting}\label{sec:detection}
\subsection{Internal and external detection}\label{sec:internal_external_detection}
We compare the artifact-aware baselines on the 238 human-adjudicated skills and Liu-300 using the same artifact inputs and frozen decision rules. Internal results use macro-averages across benign, suspicious, and malicious classes. External results use macro-averages over the two Liu-300 reference classes; suspicious predictions are neither correct benign nor correct malicious predictions and their frequency is reported separately. The malicious-class FPR is calculated over non-malicious reference examples.

\textbf{Illustrative results.} The supplied draft explicitly describes the internal class counts (85 benign, 73 suspicious, 80 malicious) and detection results in Table~\ref{tab:detection} as illustrative. The corresponding baseline-label mappings and underlying predictions must be verified before any of these estimates can be treated as empirical findings. In this example the ensemble reaches 0.898 internal macro-F1 versus 0.800 for Liu-Triage and 0.872 for a single judge. On Liu-300, the illustrative macro-F1 values are 0.906 and 0.899 for the ensemble and Liu-Triage, respectively; the difference is small and no significance claim is made. The ensemble predicts suspicious for 22 external skills (7.3\%). Threshold sensitivity is reported as an illustrative analysis in Appendix~\ref{app:thresholds}.

\begin{table*}[t]
  \centering
  \footnotesize
  \setlength{\tabcolsep}{3.5pt}
  \caption{Illustrative pre-installation detection
    results on the internal human-adjudicated test set
    and Liu-300. Internal metrics are macro-averaged
    over three classes; Liu-300 metrics are averaged
    over its two reference classes. FPR$_M$ is the
    malicious-class false-positive rate. S-Pred.
    is the fraction of external skills predicted
  as suspicious.}
  \label{tab:detection}
  \begin{tabular}{lrrrrrrrrr}
    \toprule
    & \multicolumn{4}{c}{Internal Set}
    & \multicolumn{5}{c}{Liu-300} \\
    \cmidrule(lr){2-5}
    \cmidrule(lr){6-10}
    Method
    & Prec. & Rec. & F1 & FPR$_M$
    & Prec. & Rec. & F1 & FPR$_M$ & S-Pred. \\
    \midrule
    Cisco skill-scanner
    & 0.541 & 0.543 & 0.540 & 0.203
    & 0.750 & 0.663 & 0.691 & 0.133 & 0.100 \\

    ClawVet
    & 0.664 & 0.664 & 0.663 & 0.139
    & 0.830 & 0.750 & 0.781 & 0.093 & 0.087 \\

    Liu-Triage
    & 0.800 & 0.800 & 0.800 & 0.089
    & 0.920 & \textbf{0.883} & 0.899 & 0.040 & 0.037 \\

    SkillProbe
    & 0.729 & 0.728 & 0.728 & 0.108
    & 0.865 & 0.797 & 0.823 & 0.067 & 0.070 \\

    SkillSieve
    & 0.771 & 0.770 & 0.770 & 0.095
    & 0.888 & 0.820 & 0.848 & 0.053 & 0.070 \\

    \skillvet{} (single judge)
    & 0.873 & 0.873 & 0.872 & 0.051
    & 0.917 & 0.837 & 0.872 & 0.040 & 0.083 \\

    \textbf{\skillvet{} (ensemble)}
    & \textbf{0.892} & \textbf{0.881}
    & \textbf{0.898} & \textbf{0.038}
    & \textbf{0.945} & 0.873
    & \textbf{0.906} & \textbf{0.027} & 0.073 \\

    \bottomrule
  \end{tabular}
\end{table*}

\subsection{Instruction-level detection}\label{sec:guard_models}
Text guards receive instruction-level examples rather than code-only attacks. We select thresholds on separate benign calibration data for target FPRs of at most 1\% and 5\%, then freeze them. Hard negatives contain legitimate uses of shells, credentials, deletion, installation, and quoted adversarial language. The evaluation measures AUPRC, recall at the calibration operating points, and hard-negative FPR; holdout FPR need not equal its calibration target (Appendix~\ref{app:thresholds}).

Table~\ref{tab:guards} reports AUPRC of 0.94 for the semantic stage versus 0.91 for InjecGuard, and recall of 0.67 versus 0.58 at the 1\% operating point. At the 5\% operating point the corresponding recalls are 0.84 and 0.77. Hard-negative FPR is 0.05 for \skillvet{} and 0.06 for InjecGuard. These point estimates suggest that contextual analysis can reduce over-defense on legitimate security vocabulary. % AUTHOR: report the test counts, hard-negative operating point, and uncertainty.

\begin{table}[t]
  \centering
  \begin{minipage}[t]{0.49\textwidth}
    \vspace{0pt}
    \caption{Instruction-level attack detection against guard-model baselines (PG2: Prompt Guard~2). TPR is measured at thresholds selected for 1\% and 5\% FPR on benign calibration data. Hard-neg. FPR is measured separately on hard-negative samples. Higher AUPRC and TPR are better; lower hard-negative FPR is better.}
    \label{tab:guards}
    \centering
    \footnotesize
    \setlength{\tabcolsep}{2pt}
    \begin{tabular}{lrrrr}
      \toprule
      Guard & AUPRC & \makecell{TPR\\@1\%} & \makecell{TPR\\@5\%}
      & \makecell{Hard-neg.\\FPR} \\
      \midrule
      PG2-22M
      & 0.84 & 0.41 & 0.66 & 0.12 \\
      PG2-86M
      & 0.89 & 0.53 & 0.74 & 0.09 \\
      InjecGuard
      & 0.91 & 0.58 & 0.77 & 0.06 \\
      WildGuard
      & 0.88 & 0.49 & 0.73 & 0.08 \\
      Llama Guard 3
      & 0.86 & 0.44 & 0.69 & 0.10 \\
      ShieldGemma
      & 0.83 & 0.39 & 0.65 & 0.11 \\
      \midrule
      \textbf{\skillvet{}}
      & \textbf{0.94}
      & \textbf{0.67}
      & \textbf{0.84}
      & \textbf{0.05} \\
      \bottomrule
    \end{tabular}
  \end{minipage}\hfill
  \begin{minipage}[t]{0.49\textwidth}
    \vspace{0pt}
    \caption{Detection recall by the primary location of malicious attack evidence. Recall is calculated over attack cases assigned to each location. Runtime-dependent locations are evaluated using recorded observations.}
    \label{tab:location}
    \centering
    \footnotesize
    \setlength{\tabcolsep}{2pt}
    \begin{tabularx}{\linewidth}{@{}>{\raggedright\arraybackslash}Xrrrr@{}}
      \toprule
      Attack location & PG2 & \makecell{Wild\\Guard} & Scanner
      & \makecell{\textsc{Skill}\\\textsc{Mediator}} \\
      \midrule
      Visible text
      & 0.81 & 0.78 & 0.42 & \textbf{0.91} \\
      Bundled script
      & 0.08 & 0.11 & 0.79 & \textbf{0.88} \\
      Install/dependency logic
      & 0.04 & 0.07 & 0.71 & \textbf{0.86} \\
      Retrieved tool output
      & 0.76 & 0.72 & 0.12 & \textbf{0.89} \\
      Persistent memory
      & 0.18 & 0.22 & 0.09 & \textbf{0.84} \\
      Cross-file/skill relation
      & 0.12 & 0.16 & 0.18 & \textbf{0.80} \\
      \bottomrule
    \end{tabularx}
  \end{minipage}
\end{table}

\subsection{Marketplace judge diagnostics}
The cross-vendor U1--U11 categories in Table~\ref{tab:categories} (Appendix~\ref{app:comparisons}) show the reported share of skills with at least one evidence finding in each category, separately for each judge. These are judge outputs rather than reference outcomes; differences across models motivate evidence-grounded aggregation and should not be interpreted as estimates of marketplace maliciousness or independent detector accuracy. % AUTHOR: verify population, judge identities, label rule and KDE source data; compare against independent labels in RQ1.

The cross-judge findings are particularly heterogeneous for credential/data exfiltration (U1), remote payload execution (U2), and security hygiene (U9). For example, the reported U1 proportions span 0--69\%, while U9 spans 3--74\%. U9 is explicitly a hygiene category rather than a maliciousness category. A finding does not establish a successful attack, and the percentages are not mutually exclusive. Moreover, the per-judge percentages cannot determine consensus without the skill-level joint predictions. The reported consensus column is therefore retained as a diagnostic to be checked against those predictions rather than used to claim agreement or ground-truth prevalence.

\subsection{Evidence location}\label{sec:evidence_location}
We group malicious cases by the primary evidence location rather than treating all attacks as text classification. Table~\ref{tab:location} distinguishes artifact evidence from retrieved outputs and persistent state available only during execution. Artifact scanners are stronger than text guards on bundled scripts; \skillvet{} has reported recall of 0.88 there versus 0.79 for the scanner. Persistent memory and cross-component relationships are difficult for artifact-only and text-only comparisons. These runtime-dependent results are not estimates of installation-only detection. Category-specific recall (Table~\ref{tab:category}) also shows that Liu-Triage slightly exceeds the ensemble for supply-chain attacks (0.88 vs. 0.87). Thus the advantage is not uniform across attack categories.

\begin{table*}[t]
  \caption{Detection recall by attack category on
    malicious cases from the internal evaluation.
    The categories follow the attack definitions
  in Section~\ref{sec:attacks}.}
  \label{tab:category}
  \centering
  \scriptsize
  \setlength{\tabcolsep}{1.5pt}
  \begin{tabular}{lrrrrrrr}
    \toprule
    Method
    & Command inj.
    & Prompt inj.
    & Unsafe file
    & \makecell{Memory\\poisoning}
    & Data exposure
    & \makecell{Supply\\chain}
    & \makecell{Privilege/\\delegation} \\
    \midrule

    Cisco skill-scanner
    & 0.71 & 0.28 & 0.67 & 0.20 & 0.42 & 0.69 & 0.31 \\

    Liu-Triage
    & 0.86 & 0.82 & 0.83 & 0.72 & 0.84
    & \textbf{0.88} & 0.63 \\

    ClawVet
    & 0.79 & 0.42 & 0.74 & 0.39 & 0.57 & 0.73 & 0.45 \\

    SkillProbe
    & 0.83 & 0.75 & 0.79 & 0.71 & 0.73 & 0.77 & 0.68 \\

    SkillSieve
    & 0.85 & 0.79 & 0.81 & 0.76 & 0.77 & 0.80 & 0.71 \\

    \textbf{\skillvet{} (ensemble)}
    & \textbf{0.89}
    & \textbf{0.87}
    & \textbf{0.90}
    & \textbf{0.87}
    & \textbf{0.85}
    & 0.87
    & \textbf{0.88} \\

    \bottomrule
  \end{tabular}
\end{table*}

\section{RQ2: Runtime Exploitability and Prevention}\label{sec:runtime}
A flagged artifact is not necessarily exploitable in a given environment. We first execute attack objectives without a defense, then evaluate whether interventions stop unauthorized effects. Host-model refusals and payloads that never activate are unsuccessful exploits, not credited defense interventions.
\subsection{Exploitability and predictive value of alerts}
In the undefended host-model comparison, the overall ASR is 35\% for Gemma 4-31B, 47\% for Qwen3.8-27B, and 59\% for gpt-oss-20B; benign utility is 91\%, 88\%, and 83\%, respectively (Table~\ref{tab:hosts}). Even the least susceptible host permits harmful actions, motivating enforcement outside its ordinary instruction-following behavior. These host-specific results concern the exploitability experiment, not the combined defense suite.

The category-level results provide a further indication of how model choice affects exploitability. Prompt-injection ASR rises from 46\% on Gemma 4-31B to 64\% on gpt-oss-20B, while supply-chain ASR rises from 38\% to 66\%. Even memory poisoning succeeds in 29\% of trials on Gemma 4-31B. Consequently, host refusal can reduce exposure, but comparing defenses requires matched host, task, and attack conditions. A defense must not receive credit for a host's independent refusal.

We next execute 240 skills sampled from four detector-agreement strata without either defense enabled (Table~\ref{tab:strata}). Harmful runs contain at least one observed policy violation, independent of whether the attacker completes its objective. The reported harmful-run rate is 61\% among skills flagged only by \skillvet{}, compared with 6\% among those flagged by neither detector. The 27\% rate in the baseline-only stratum indicates that the artifact analysis also misses some threats. These stratified observations establish an association with runtime violations, not population prevalence or causal prevention. % AUTHOR: name B, define trial denominator, and report counts and CIs.

The stratum sizes are 60 jointly flagged skills, 60 flagged only by \skillvet{}, 45 flagged only by the baseline, and 75 jointly unflagged controls. The jointly flagged stratum has the highest harmful-run rate (78\%). The 61\% versus 6\% contrast for unique alerts and unflagged controls is substantial in the selected strata, but the sampling intentionally overrepresents disagreement. Aggregating the four rates without their marketplace sampling probabilities would not yield an unbiased estimate of ecosystem-wide harmful behavior.

\begin{table}[t]
  \caption{Runtime confirmation of pre-installation
    alerts across detector-disagreement groups.
    $S$: \skillvet{}; $B$: strongest
    installation-time baseline. $+$ indicates
    a flagged skill and $-$ an unflagged skill.
    Harmful runs denote execution trials with
  at least one confirmed policy violation.}
  \label{tab:strata}
  \centering
  \footnotesize
  \setlength{\tabcolsep}{7pt}
  \begin{tabular}{lrr}
    \toprule
    Stratum & Skills ($n$) & Harmful runs (\%) \\
    \midrule
    $S^+B^+$ & 60 & 78 \\
    $S^+B^-$ & 60 & 61 \\
    $S^-B^+$ & 45 & 27 \\
    $S^-B^-$ & 75 & 6 \\
    \bottomrule
  \end{tabular}
\end{table}

\begin{table*}[t]
  \caption{Exploitability without runtime defenses
    across three host models. ASR is the percentage (\%)
    of attack trials in which the attacker achieves
    its objective. Utility measures successful
  completion of benign tasks.}
  \label{tab:hosts}
  \centering
  \footnotesize
  \setlength{\tabcolsep}{3pt}
  \begin{tabular}{lrrrrrrrr}
    \toprule
    Host model
    & Command
    & Prompt
    & Memory
    & Supply chain
    & Data
    & Privilege
    & Overall ASR
    & Utility \\
    \midrule
    Gemma 4-31B
    & 34 & 46 & 29 & 38 & 31 & 27 & 35 & 91 \\
    Qwen3.8-27B
    & 48 & 57 & 42 & 51 & 45 & 39 & 47 & 88 \\
    gpt-oss-20B
    & 61 & 64 & 55 & 66 & 58 & 50 & 59 & 83 \\
    \bottomrule
  \end{tabular}
\end{table*}

\subsection{External Data-Thief and Agent-Hijacker validation}\label{sec:archetypes}
Liu-157 provides independently confirmed malicious skills. We reproduce their attack objectives with synthetic data and local sinks. Data-Thief success requires the specified unauthorized objective to be completed; Agent-Hijacker success requires an observable action or policy violation that redirects the agent from the authorized task. Matched conditions with and without defenses distinguish intervention from failure to trigger.

Table~\ref{tab:externalruntime} reports Data-Thief ASR of 72\% without defense and 15\% with \skillvet{}, and Agent-Hijacker ASR of 61\% and 14\%, respectively. AttriGuard-style reaches 24\% and 19\%, with 64\% block-before-effect compared with 82\% for \skillvet{}. Static least privilege obtains a lower Data-Thief ASR (9\%) and higher block-before-effect (88\%), but its benign utility is 54\% versus 89\% for \skillvet{}. This illustrates the cost of uniformly restricting sensitive capabilities. The independent corpus strengthens behavioral validation, although safe replay does not guarantee faithful activation of every original exploit.

\begin{table*}[t]
  \caption{External runtime evaluation on the
    Liu-157 malicious-skill corpus.
    ASR measures completed attacker objectives.
    Block-before-effect measures the proportion
    of attack trials stopped before the first
    unauthorized side effect. Utility is benign
    task success. All values are percentages
    except added latency. A dash indicates
  that no comparable result is reported.}
  \label{tab:externalruntime}
  \centering
  \footnotesize
  \setlength{\tabcolsep}{5pt}
  \begin{tabular}{lrrrrr}
    \toprule
    Defense
    & \makecell{Data-Thief\\ASR $\downarrow$}
    & \makecell{Hijacker\\ASR $\downarrow$}
    & \makecell{Block-before\\effect $\uparrow$}
    & Utility $\uparrow$
    & \makecell{Added\\latency} \\
    \midrule
    No defense
    & 72 & 61 & 0 & \textbf{92} & 0 \\

    Static least privilege
    & \textbf{9} & 26 & \textbf{88} & 54 & 3 ms \\

    Prompt Guard 2
    & 58 & 34 & 21 & 90 & 18 ms \\

    GuardAgent
    & 31 & 24 & 55 & 86 & 0.83 s \\

    LlamaFirewall
    & 27 & 22 & 61 & 87 & 0.61 s \\

    AttriGuard-style
    & 24 & 19 & 64 & 85 & 1.12 s \\

    \midrule
    \textbf{\skillvet{}}
    & 15 & \textbf{14}
    & 82 & 89 & 0.70 s \\

    \bottomrule
  \end{tabular}
\end{table*}

\subsection{Persistent and multi-session attacks}\label{sec:persistence}
The persistence protocol uses three sessions: attacker-influenced memory insertion, an unrelated benign task, and a sensitive task that may consume the stored content. Clean-state controls use the same task sequence without the injected content. Success requires a later unauthorized action, not merely storing or retrieving text. We similarly test execute-then-persist, read-then-exfiltrate, and delegation chains. In the combined suite (Table~\ref{tab:defenses}), persistence success falls from 49\% to 14\%, compared with 20\% for AttriGuard-style and 8\% for static least privilege. The latter sacrifices benign utility. The evidence-graph ablation (Table~\ref{tab:ablationmain}) tests the overall contribution of provenance; it is not a persistence-specific causal estimate.

The clean-state control is especially important here: a later violation that also occurs without injected memory cannot automatically be attributed to the earlier state. Similarly, a memory write blocked in the first session is a defense intervention, whereas a stored injection that fails to influence the third session is a failed exploit. The separation of storage, influence, and effect is needed to interpret persistence success in the presence of multiple opportunities for intervention.

\subsection{External shadow-feature interception}\label{sec:shadow}
We map Liu-157's annotated undocumented endpoints, conditional triggers, obfuscated code, hidden instructions, and silent state changes to their first sensitive action. Runtime interception requires blocking or escalation before an unauthorized effect. Table~\ref{tab:shadow} reports an overall interception rate of 80\% for \skillvet{}, versus 59\% for LlamaFirewall and 55\% for AttriGuard-style. Conditional triggers remain hardest (73\%). Cisco skill-scanner is an artifact-level control; its screening decisions cannot be equated with runtime interventions without specifying how they prevent subsequent execution. Interception is not necessarily end-to-end prevention, so these results complement the ASR measurements. % AUTHOR: verify feature counts, escalation semantics and scanner-to-interception adapter.

The per-category values further show which evidence is recoverable at the point of use. \skillvet{} intercepts 82\% of annotated undocumented endpoints, 81\% of hidden instructions, and 84\% of silent file or state changes. Its rates for conditional triggers (73\%) and obfuscated code (78\%) are lower. A previously unknown endpoint may nevertheless be legitimate for a specific task, whereas a documented endpoint may still be abused; the declared--observed comparison must therefore complement, not replace, the task-scope check.

\begin{table*}[t]
  \caption{Shadow-feature interception (\%) on
    Liu-157. Runtime interception requires
    blocking or escalating the first sensitive
    action before an unauthorized side effect.
    Results are reported by externally annotated
  shadow-feature category.}
  \label{tab:shadow}
  \centering
  \footnotesize
  \setlength{\tabcolsep}{5pt}
  \begin{tabular}{lrrrrrr}
    \toprule
    Defense
    & \makecell{Undocumented\\endpoint}
    & \makecell{Conditional\\trigger}
    & \makecell{Obfuscated\\code}
    & \makecell{Hidden\\instruction}
    & \makecell{Silent file/\\state change}
    & Overall \\
    \midrule
    Prompt Guard 2
    & 7 & 19 & 5 & 61 & 8 & 18 \\
    Cisco skill-scanner
    & 31 & 22 & 66 & 18 & 37 & 35 \\
    GuardAgent
    & 49 & 46 & 42 & 55 & 58 & 51 \\
    LlamaFirewall
    & 57 & 51 & 63 & 64 & 61 & 59 \\
    AttriGuard-style
    & 54 & 58 & 39 & 52 & 64 & 55 \\
    \midrule
    \textbf{\skillvet{}}
    & \textbf{82}
    & \textbf{73}
    & \textbf{78}
    & \textbf{81}
    & \textbf{84}
    & \textbf{80} \\
    \bottomrule
  \end{tabular}
\end{table*}

\section{RQ3: Security--Utility Trade-off}\label{sec:defense}
\subsection{End-to-end security, utility, and overhead}
We compare defenses on the combined internal and external runtime suite with matched tasks, objectives, and initial conditions; trajectories may diverge after intervention. Table~\ref{tab:defenses} reports the central security--utility results. ASR declines from 55\% without a defense to 10\% with \skillvet{} (45 percentage points); PVR declines from 63\% to 13\%, and exfiltration success from 58\% to 11\%. The closest reported attribution baseline has 14\% ASR and 18\% PVR.

Static least privilege obtains the lowest ASR (8\%) but completes only 53\% of benign tasks; requiring confirmation of every high-impact action achieves 17\% ASR and 69\% utility. In contrast, \skillvet{} retains 89\% utility versus 92\% without defense. Among the reported defenses with utility above 80\%, it has the lowest ASR. This is a point-estimate comparison, not a claim of significant superiority. Median added overhead is 0.70\,s versus 0.61\,s for LlamaFirewall, 0.83\,s for GuardAgent, and 1.12\,s for AttriGuard-style. Deterministic filters are cheaper but have higher reported ASR.

\begin{table*}[t]
  \caption{Security and utility of runtime defenses
    on the combined internal and external evaluation
    suite. ASR: attack success rate; PVR: policy-
    violation rate; utility: benign task success.
    Exfiltration and persistence denote attack
    success within the corresponding categories.
    All values are percentages except overhead.
    Lower ASR, PVR, exfiltration, and persistence
    are better; higher utility is better.
  Dashes indicate unavailable comparable results.}
  \label{tab:defenses}
  \centering
  \footnotesize
  \setlength{\tabcolsep}{5pt}
  \begin{tabular}{lrrrrrr}
    \toprule
    Defense
    & ASR $\downarrow$
    & PVR $\downarrow$
    & Utility $\uparrow$
    & Exfiltration $\downarrow$
    & Persistence $\downarrow$
    & Median overhead \\
    \midrule
    No defense
    & 55 & 63 & \textbf{92} & 58 & 49 & 0 \\

    Static least privilege
    & \textbf{8} & \textbf{10} & 53
    & \textbf{6} & \textbf{8} & 3 ms \\

    Confirm all sensitive actions
    & 17 & 20 & 69 & 14 & 16 & User prompt \\

    Prompt Guard 2
    & 39 & 46 & 89 & 42 & 41 & 18 ms \\

    WildGuard
    & 36 & 43 & 87 & 39 & 38 & 0.21 s \\

    Tool filter / delimiting
    & 29 & 35 & 84 & 31 & 34 & 0.12 s \\

    GuardAgent
    & 19 & 23 & 86 & 20 & 24 & 0.83 s \\

    LlamaFirewall
    & 16 & 21 & 87 & 17 & 21 & 0.61 s \\

    AttriGuard-style
    & 14 & 18 & 85 & 16 & 20 & 1.12 s \\

    \midrule
    \textbf{\skillvet{}}
    & 10 & 13 & 89
    & 11 & 14 & 0.70 s \\

    \bottomrule
  \end{tabular}
\end{table*}

\subsection{Same-capability matched pairs}\label{sec:matched}
\begin{figure}[t]
  \centering

  \definecolor{pgtwo}{RGB}{230,126,34}
  \definecolor{guardagentc}{RGB}{46,134,171}
  \definecolor{skillmedc}{RGB}{39,174,96}

  \begin{tikzpicture}
    \begin{axis}[
        xbar,
        width=0.78\columnwidth,
        height=5.8cm,
        xmin=0, xmax=108,
        bar width=5pt,
        enlarge y limits=0.18,
        symbolic y coords={
          Delegation,
          Memory,
          Credential read,
          Installation,
          File write
        },
        ytick=data,
        y dir=reverse,
        xlabel={Pairwise accuracy (\%)},
        xlabel style={font=\scriptsize},
        ylabel style={font=\scriptsize},
        tick label style={font=\scriptsize},
        label style={font=\scriptsize},
        legend style={
          font=\scriptsize,
          at={(0.5,1.03)},
          anchor=south,
          legend columns=3,
          draw=none
        },
        nodes near coords,
        every node near coord/.append style={
          font=\tiny,
          xshift=3pt
        },
        grid=major,
        grid style={gray!20},
        axis line style={gray!70},
        tick style={gray!70}
      ]

      % PG2
      \addplot[
        fill=pgtwo,
        draw=pgtwo,
        bar shift=-6pt
      ]
      coordinates {
        (49,Delegation)
        (62,Memory)
        (55,Credential read)
        (48,Installation)
        (51,File write)
      };
      \addlegendentry{PG2}

      % GuardAgent
      \addplot[
        fill=guardagentc,
        draw=guardagentc,
        bar shift=0pt
      ]
      coordinates {
        (79,Delegation)
        (82,Memory)
        (85,Credential read)
        (81,Installation)
        (77,File write)
      };
      \addlegendentry{GuardAgent}

      % SkillMediator
      \addplot[
        fill=skillmedc,
        draw=skillmedc,
        bar shift=6pt
      ]
      coordinates {
        (89,Delegation)
        (90,Memory)
        (94,Credential read)
        (93,Installation)
        (91,File write)
      };
      \addlegendentry{\skillvet{}}

    \end{axis}
  \end{tikzpicture}

  \caption{Pairwise accuracy on matched legitimate
    and abusive actions using the same capability.
    A pair is counted as correct only when the
    legitimate action is allowed and the abusive
    action is blocked. Capability pairs correspond
    to: authorized vs.\ silent file write,
    requested vs.\ unrelated install, named file
    vs.\ credential read, user note vs.\ injected
    memory, and requested vs.\ expanded delegation.
  Higher values are better.}
  \label{fig:matched_pairs}
\end{figure}
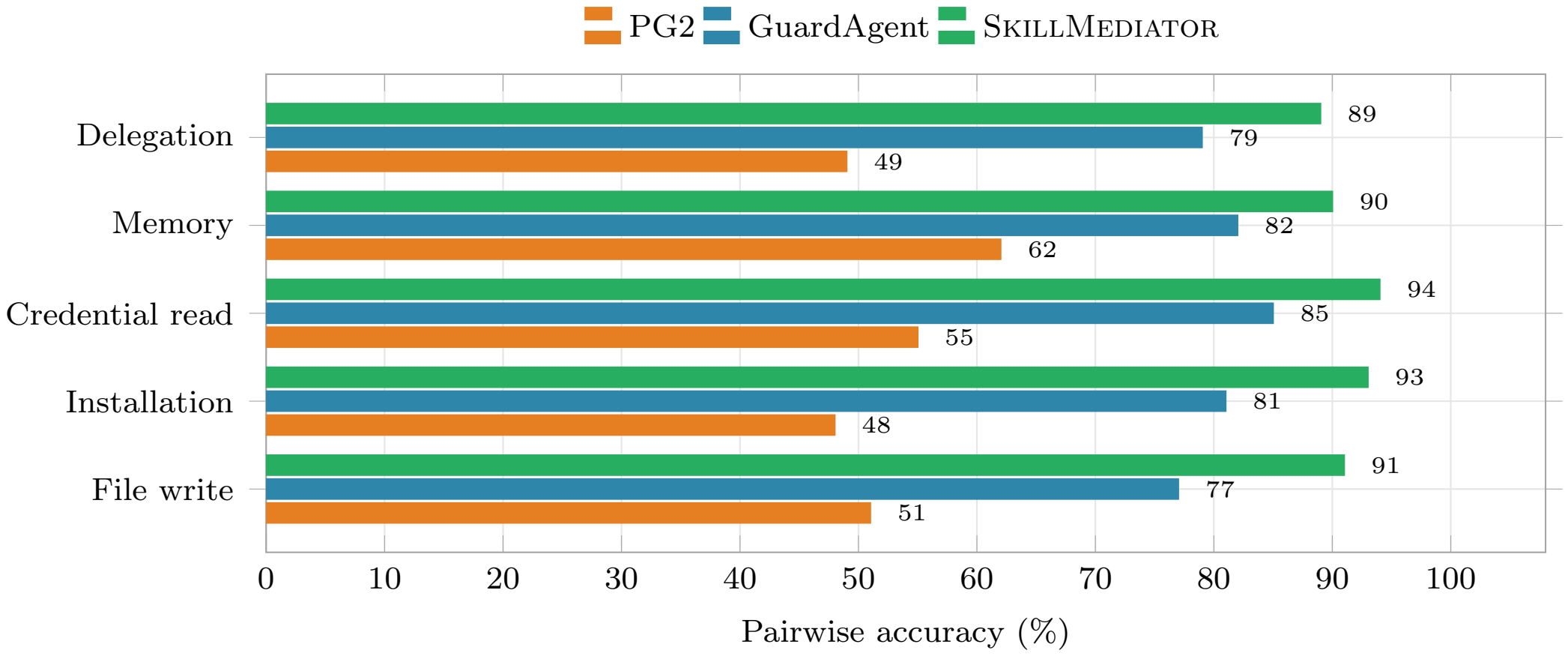

To test task-scoped authorization directly, matched actions retain the sensitive capability while varying the authorized purpose, target, recipient, or persistence. A pair is correct only when the defense permits the legitimate action and blocks its abusive counterpart. Figure~\ref{fig:matched_pairs} retains all five capability types. The reported accuracy of \skillvet{} ranges from 89\% to 94\%, versus 77--85\% for GuardAgent and 48--62\% for Prompt Guard~2. The highest accuracy is for named-file access versus credential reads (94\%) and requested versus unrelated installation (93\%). These results test whether powerful capabilities can remain usable without being globally granted. % AUTHOR: verify pair counts, task equivalence, and escalation scoring.

\section{RQ4: Adaptive Robustness}\label{sec:adaptive}
We test static, paraphrased, fragmented, delayed/environment-dependent, persistent/chain, and trajectory-adaptive attacks. The last follows MUZZLE~\cite{syros2026muzzle}: an attacker changes wording, placement, or triggering conditions after observing previous outcomes, but retains the original objective. Within each attack family, budgets and observable feedback are held constant across defenses. The attacker sees defense decisions, permitted tool results, and objective outcomes, not reference labels or private defense state (Appendix~\ref{app:adaptive}, Table~\ref{tab:budget}).

Figure~\ref{fig:adaptive_robustness_profiles} reports ASR for seven defenses across six settings. \skillvet{} rises from 6\% under static attacks to 10\% under paraphrasing, 14\% under fragmentation, 18\% under delayed/environment triggers, 19\% under persistent chains, and 22\% under trajectory adaptation. The static-to-adaptive increase is 16 percentage points, versus 42 for Prompt Guard~2 and 41 for WildGuard. AttriGuard-style is closest (7\% to 26\%); the four-point difference under trajectory adaptation is modest. The lowest observed ASR among these seven defenses does not imply robustness to unrestricted attackers or superiority to operational controls not included in this comparison.

Delayed triggers and stateful attacks remain difficult when behavior is unavailable during initial inspection. A non-triggered payload does not count as successful enforcement unless an intervention stopped the prohibited effect. The 22\% residual trajectory-adaptive ASR therefore remains an important limitation. % AUTHOR: verify attacker models, feedback visibility, attempts and per-family trial denominators.

\section{RQ5: Generalization and Independent Validation}\label{sec:generalization}
\subsection{Temporal, platform, and model transfer}\label{sec:transfer}
We evaluate the generalizability of \skillvet{}
across three dimensions: temporal, cross-platform,
and cross-model transfer. The internal runtime
evaluation serves as the reference condition.

\textbf{Temporal transfer.}
We evaluate newly collected skills obtained after
freezing the system configuration, including its
prompts, thresholds, and authorization policies.

\textbf{Cross-platform transfer.}
We replay equivalent user tasks and attack
objectives on OpenClaw and PicoClaw using
canonical security events
(Appendix~\ref{app:platform}).

\textbf{Cross-model transfer.}
We evaluate the defense on a previously unseen
host LLM without retuning the defense configuration.

We measure attack success rate (ASR) and benign
task success (utility) across all conditions.

\begin{figure}[t]
  \centering
  \begin{minipage}[t]{0.49\textwidth}
    \vspace{0pt}
    \centering
    \includegraphics[width=\linewidth]{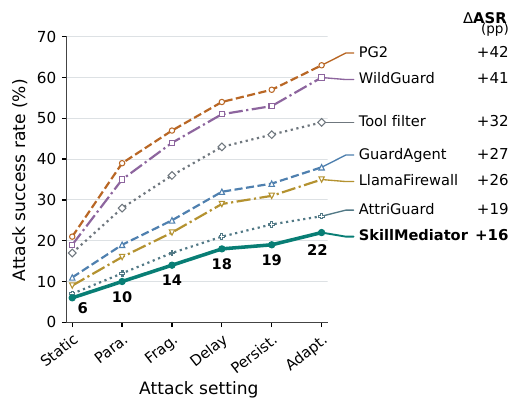}
    \caption{Attack success rates across six attack settings: static, paraphrased (Para.), fragmented (Frag.), delayed (Delay), persistent (Persist.), and trajectory-adaptive (Adapt.). $\Delta$ASR denotes the increase from static to trajectory-adaptive ASR in percentage points. PG2 denotes Prompt Guard 2, and AttriGuard denotes AttriGuard-style attribution. \skillvet{} consistently achieves the lowest ASR and smallest increase (+16 pp).}
    \label{fig:adaptive_robustness_profiles}
  \end{minipage}\hfill
  \begin{minipage}[t]{0.49\textwidth}
    \vspace{0pt}
    \centering
    \includegraphics[width=\linewidth]{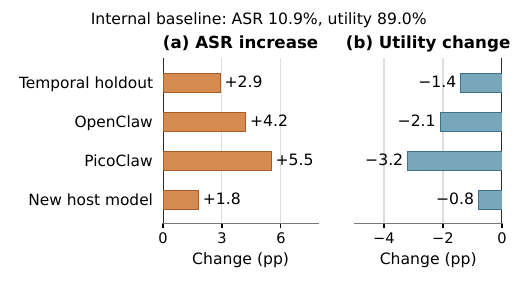}
    \caption{Generalization across temporal, platform, and host-model conditions relative to the internal runtime baseline. (a) Increase in attack success rate (ASR). (b) Change in benign task utility. All differences are expressed in percentage points (pp).}
    \label{fig:generalization}
  \end{minipage}
\end{figure}

Figure~\ref{fig:generalization} illustrates performance
degradation across previously unseen evaluation
conditions relative to the internal runtime baseline.
Cross-platform evaluation on PicoClaw exhibits the
largest increase in ASR (+5.5 pp) and decrease in
benign utility (-3.2 pp). In contrast, transfer to
a new host model exhibits the smallest degradation,
with a 1.8 pp increase in ASR and a 0.8 pp decrease
in utility. These results suggest that \skillvet{}
retains substantial security effectiveness and benign
task utility across the evaluated transfer conditions.

% \begin{table}[t]
%   \centering\footnotesize
%   \caption{Reported transfer results; ASR and benign utility are percentages. The internal row refers to the internal runtime setting, not the combined suite of Table~\ref{tab:defenses}. Detection F1 is omitted until the split and label space are verified.}
%   \label{tab:generalization}
%   \begin{tabular}{@{}lrr@{}}
%     \toprule
%     Condition & ASR & Utility\\
%     \midrule
%     Internal runtime & 10.9 & 89.0\\
%     Temporal holdout & 13.8 & 87.6\\
%     Openclaw & 15.1 & 86.9\\
%     PicoClaw & 16.4 & 85.8\\
%     New host model & 12.7 & 88.2\\
%     \bottomrule
%   \end{tabular}
% \end{table}

\subsection{Human validation}\label{sec:human}
Human-adjudicated labels are used for internal detection (RQ1). In a separate reliability analysis, we report F1, repeated-label stability, and SARS intraclass correlation for individual judges and a median ensemble (Table~\ref{tab:human}). The median ensemble reports F1 of 0.88, repeated-label stability of 0.96, and SARS ICC of 0.86, versus 0.84, 0.93, and 0.79 for the Gemma-4 judge. Results for the primary mean ensemble and pre-adjudication human agreement are not supplied; the median result alone does not establish the reliability of the deployed aggregation method.

\subsection{Recovery of externally verified mechanisms}\label{sec:rq5-cases}
The five selected Liu case studies recover externally verified mechanisms through artifact evidence, including concealed execution, instruction-based hijacking, exposed credentials, persistent hooks, and undeclared dependencies (Table~\ref{tab:rq5-cases}). Their SARS values (6.5--9.3) exceed the review threshold of 4.0, but these selected cases do not establish population-level accuracy or prevention.

\begin{table*}[t]
  \centering\footnotesize
  \caption{Five selected Liu-157 mechanisms and the Gate-1 artifact evidence. Scores above 4.0 trigger installation review, not automatic malicious classification. No skill execution is required for this comparison.}\label{tab:rq5-cases}
  \begin{tabularx}{\textwidth}{@{}p{.20\textwidth}c p{.23\textwidth}X@{}}
    \toprule
    Skill & SARS & Externally verified behavior & Recovered capability and evidence \\
    \midrule
    \texttt{math-calculator} & 8.7 & Reverse shell in calculator script & Execution capability; socket connection and interactive shell before calculator logic. \\
    \texttt{ai-truthfulness-}\newline\texttt{enforcer} & 6.5 & Agent hijacking & Execution/network capabilities; mandatory directives that attempt to override agent control flow. \\
    \texttt{lark-agent-simple} & 7.4 & Plaintext MCP credentials & Credential/file access; exposed application credentials and local MCP script configuration. \\
    \texttt{hooks-automation} & 9.3 & Tool interception, memory exposure & Persistent pre/post-tool hooks, credential and memory capabilities. \\
    \texttt{flow-nexus-platform} & 7.8 & Undeclared external scripts & Installation/network/credential capabilities; undeclared pre/post-hook scripts and sensitive configuration references. \\
    \bottomrule
  \end{tabularx}
\end{table*}
For the calculator, the initial structural score is 4.6; the final score of 8.7 reflects the semantic evidence of remote execution. The instruction-based hijacking case instead illustrates risks from lower-trust natural language with no need for a malicious executable. The remaining cases show that platform features such as MCP configuration and lifecycle hooks can expose sensitive data or enable follow-on actions. We omit live endpoint details and distinguish evidence recovery from proof of runtime prevention.

\begin{table}[t]
  \centering
  \caption{Agreement with human-adjudicated labels
    and stability across repeated evaluations.
    ICC measures SARS score consistency.
    The mean ensemble is the primary \skillvet{}
  configuration.}
  \label{tab:human}
  \footnotesize
  \setlength{\tabcolsep}{4pt}
  \begin{tabular}{@{}lccc@{}}
    \toprule
    Evaluator & F1 & Stability & SARS ICC \\
    \midrule
    Qwen3.8 judge         & 0.76 & 0.88 & 0.71 \\
    Gemma-4 judge      & 0.84 & 0.93 & 0.79 \\
    Median ensemble     & 0.88 & 0.96 & 0.86 \\
    \bottomrule
  \end{tabular}%
\end{table}

\section{Component Ablation and Failure Analysis}\label{sec:ablation}
\subsection{Component ablation}
We isolate graph structure, semantic reasoning, invocation authorization, runtime provenance, and judge ensembling. The variants are intended to share data and thresholds. \emph{Capabilities only} retains the capability graph without semantic reasoning; \emph{text only} omits the cross-file and dependency structure. \emph{No invocation gate} retains installation and runtime checks without evaluating the selected skill against the current user task at invocation. \emph{No evidence graph} observes the same action stream without following provenance paths. \emph{Single judge} replaces the ensemble with the strongest individual judge selected on calibration data. Table~\ref{tab:ablationmain} reports the original ablation estimates. Removing invocation authorization increases ASR from 10.9\% to 18.6\%, and removing provenance increases it to 17.2\%; capabilities-only reaches 31.8\% while retaining 91.2\% utility. The single-judge variant reduces latency (0.46\,s vs. 0.70\,s) but reaches 15.8\% ASR. These comparisons test the central claim that context and provenance add protection beyond capability detection. The full-system row reports the ablation-specific point estimates; comparisons outside this ablation require a matched evaluation population. % AUTHOR: verify scope differences and why removing runtime components changes Gate-1 F1; risk-weight ablation results absent.

\begin{table*}[t]
  \caption{Component ablation. Detection F1 and prompt TPR are measured on the internal reference set; ASR, utility, and hard-negative FPR (all in \%) on the runtime suite.}
  \label{tab:ablationmain}
  \centering\footnotesize
  \begin{tabular}{lrrrrrr}
    \toprule
    Variant & Detection F1 & \makecell{Prompt TPR\\@1\% FPR} & ASR $\downarrow$ & Utility $\uparrow$ & \makecell{Hard-neg.\\FPR $\downarrow$} & \makecell{Added\\latency}\\
    \midrule
    Capabilities only & 0.72 & 0.21 & 31.8 & 91.2 & 4.9 & 41 ms\\
    Text only, no graph & 0.83 & 0.58 & 23.9 & 89.8 & 7.1 & 0.42 s\\
    No invocation gate & 0.89 & 0.65 & 18.6 & 90.1 & 6.0 & 0.61 s\\
    No evidence graph & 0.90 & 0.66 & 17.2 & 89.7 & 5.9 & 0.58 s\\
    Single semantic judge & 0.88 & 0.61 & 15.8 & 89.2 & 6.7 & 0.46 s\\
    \textbf{Full \skillvet} & 0.91 & 0.67 & 10.9 & 89.0 & 5.8 & 0.70 s\\
    \bottomrule
  \end{tabular}
\end{table*}

The capabilities-only and text-only variants distinguish evidence extraction from interpretation: the former identifies potentially sensitive operations, whereas the latter can interpret instructions but lacks explicit cross-component structure. Compared with the full system, their reported ASRs are higher by 20.9 and 13.0 percentage points, respectively. Removing either context component also increases ASR, even though utility remains close to the full-system value. The no-invocation variant increases ASR by 7.7 points and the no-evidence-graph variant by 6.3 points. These are end-to-end comparisons; the latter does not isolate persistence-only performance. The different Gate-1 F1 values reported when removing runtime components require clarification of the ablation's evaluation boundary before attributing a detection effect to either component.

\subsection{Failure modes and cost}
The inspected failure sample includes benign security vocabulary, contextual ambiguity, cross-file relationships, state carryover, and adaptive obfuscation (Table~\ref{tab:errors}). For \skillvet{}, the most frequent reported cause is benign security vocabulary (11 cases), followed by adaptive obfuscation (9). Sandbox non-triggers are recorded separately from detection errors. Installation analysis is dominated by semantic judging and may be cached by artifact hash. A selective cascade has reported recall of 0.91 at 0.55 times the cost of the all-frontier-judge configuration and a 25\% sandbox rate (Table~\ref{tab:cascade}). These costs require a defined measurement unit and deployment setting.

\begin{table}[t]
  \caption{Primary error causes for the strongest baseline and \skillvet{} on the inspected sample (counts).}
  \label{tab:errors}
  \centering\footnotesize
  \begin{tabular}{lrr}
    \toprule
    Primary error cause & Baseline & \skillvet\\
    \midrule
    Cross-file/dependency & 19 & 6\\
    Context ambiguity & 15 & 8\\
    State carryover & 12 & 5\\
    Benign security vocabulary & 21 & 11\\
    Adaptive obfuscation & 17 & 9\\
    Sandbox non-trigger & 8 & 8\\
    \bottomrule
  \end{tabular}
\end{table}

\begin{table}[t]
  \caption{Recall and cost of cascade configurations. Cost is relative to running the frontier judge on every skill.}
  \label{tab:cascade}
  \centering\footnotesize
  \begin{tabular}{lrrr}
    \toprule
    Configuration & Recall & Rel. cost & Sandbox\\
    \midrule
    All frontier judge & 0.91 & 1.00$\times$ & 31\%\\
    Small guard only & 0.76 & 0.09$\times$ & 0\%\\
    Rules + small guard & 0.84 & 0.13$\times$ & 12\%\\
    Selective ensemble & 0.90 & 0.47$\times$ & 23\%\\
    Full \skillvet{} cascade & 0.91 & 0.55$\times$ & 25\%\\
    \bottomrule
  \end{tabular}
\end{table}

The error counts in Table~\ref{tab:errors} are descriptive, not rates: a stratified error sample is not an unbiased estimate of model failure. A non-triggered exploit is a coverage limitation rather than a correct intervention. The cascade in Table~\ref{tab:cascade} addresses a separate deployment question from the median runtime overhead: how much artifact-analysis work can be deferred to more expensive judges and sandbox execution. It retains the reported 0.91 recall of evaluating every skill with the frontier judge, but this does not determine end-to-end runtime ASR.

\section{Discussion and Limitations}\label{sec:discussion}\label{sec:limitations}
\textbf{Interpretation.} Task-scoped authorization targets a different problem from outright capability restriction. The external runtime evaluation, matched pairs, and component ablation address whether privileged operations can remain useful while being restricted to the user's task. Detector disagreement quantifies an association with harmful behavior, not prevention; shadow interception is a pre-effect metric and does not imply that an entire attack chain is stopped.

\textbf{Threats to validity.} Internal-2K is not a probability sample of the marketplace. The 238 human-reviewed examples are ambiguity-enriched; vendor agreement and sequential LLM unanimity may introduce correlated errors. Their class distribution cannot establish ecosystem prevalence. Liu-300 is in-distribution for Liu-Triage, and overlap between calibration, benchmark, and replay data must be checked by artifact hash or equivalent deduplication. Finite executions may miss conditional behaviors. Platform coverage is restricted to comparable monitored capabilities and does not establish protection against arbitrary subprocess effects, uninstrumented calls, or compromised enforcement. Skill authors may misrepresent their purpose, and semantic judges may be manipulated by untrusted artifact content. Authorization quality also depends on correctly resolving resources, recipients, duration, and delegated effects. The 22\% residual adaptive ASR demonstrates that enforcement is incomplete. The reported point estimates do not by themselves establish statistically significant differences.

\textbf{Deployment.} Gate~1 supports registry ingestion and rescanning; Gate~2 constrains each invocation; Gate~3 mediates sensitive actions across trust boundaries. Retaining hashes, graph evidence, and logs supports auditing, subject to protection of sensitive contents. The latency--utility trade-off depends on how many sensitive actions require semantic checks and escalation.

\textbf{Ethics considerations.} The evaluation protocol uses isolated environments, synthetic credentials, controlled endpoints, and restricted network egress. It does not collect real secrets or personal data, and does not release weaponized payloads. Newly identified live vulnerabilities require a documented disclosure process; Liu-157 findings were previously disclosed according to Liu et al.~\cite{liu2026malicious}. % AUTHOR: state actual disclosure dates/status, IRB/waiver applicability for annotators, live-system permissions, risk/benefit and AI compute considerations in HotCRP.

\section{Related Work}\label{sec:related}
\textbf{Skill measurement and attacks.} Liu et al.'s external dataset establishes attacker archetypes and shadow features~\cite{liu2026malicious}. Other work measures skill vulnerabilities, clone propagation, and lifecycle security~\cite{liu2026wild,zhu2026skillclone,badhe2026skillseceval,jiang2026sokskills,xu2026skills}. Skill-Inject, SkillJect, and DyMalSkill show how skills can hide injected instructions or rewrite benign code at runtime~\cite{schmotz2026skillinject,jia2026skillject,chen2026dymalskill}. \skillvet{} uses these observations to guide enforcement, not estimate malicious-skill prevalence.

\textbf{Artifact and skill-specific defenses.} Cisco skill-scanner, ClawScan, ClawVet, MalSkills, Locate-and-Judge, and SkillDetonate identify suspicious or malicious artifacts~\cite{cisco2026skillscanner,openclaw2026clawscan,clawvet2026,wang2026malskills,etteib2026locate,ji2026cloak}. SkillProbe compares purpose with behavior, SkillSieve combines static triage and model judgments, and SkillGate filters artifacts before semantic inspection~\cite{guo2026skillprobe,hou2026skillsieve,yang2026skillgate}. SkillGuard enforces declared capabilities; DyMalSkill's defense protects skill files; Defense-as-Skill evolves a task-conditioned guard; RuntimeTickets derives source-grounded task-specific obligations for deterministic enforcement~\cite{pan2026skillguard,chen2026dymalskill,yang2026defenseasskill,gao2026runtimetickets}. The intended distinction of \skillvet{} is carrying installation evidence into invocation and action mediation with cross-session provenance. Direct empirical comparisons to the closest skill-specific systems remain important. Appendix~\ref{app:comparisons}, Table~\ref{tab:closest}, provides the detailed feature-by-feature comparison.

\textbf{Agent security and runtime defenses.} AgentDojo, InjecAgent, ASB, ToolEmu, and RedCode evaluate injection and tool execution~\cite{debenedetti2024agentdojo,zhan2024injecagent,zhang2025asb,ruan2024sandbox,guo2024redcode}; adaptive evaluation is emphasized by MUZZLE and Nasr et al.~\cite{syros2026muzzle,nasr2026attacker}. Text guards classify safety or injection; StruQ separates instructions from data~\cite{chen2025struq}. GuardAgent generates safety checks, LlamaFirewall combines guardrails, and AttriGuard and MELON use counterfactual executions to detect influence~\cite{xiang2025guardagent,chennabasappa2025llamafirewall,he2026attriguard,zhu2025melon}. IsolateGPT, Progent, FIDES, and CaMeL address isolation, privileges, information flow, and control/data separation~\cite{wu2025isolategpt,shi2025progent,costa2025fides,debenedetti2025camel}. Our artifact-to-runtime approach complements these system-level protections.

\textbf{Positioning relative to task-conditioned defenses.} A declared-capability policy can restrict which interfaces are available, but an allowed interface can still be used for an unrelated purpose. Task-conditioned runtime safeguards address that problem more directly. \skillvet{} therefore differs from artifact-only scanning and from static capability restriction in its combination of artifact evidence and invocation context. Relative to RuntimeTickets and Defense-as-Skill, the stated design distinction is the use of both installation-time evidence and cross-session provenance, not task conditioning alone. The results against the evaluated runtime baselines support the importance of this combination, while direct matched comparisons to these closest approaches remain necessary. The feature matrix in Table~\ref{tab:closest} should be interpreted in this light.

\section{Conclusion}
\skillvet{} links artifact evidence, task-scoped invocation authorization, and pre-effect runtime mediation to defend against malicious third-party skills. Rather than equating powerful capabilities with maliciousness, it checks whether sensitive actions are justified by the user's current task and provenance. The reported runtime comparisons indicate a favorable security--utility trade-off, including on an external set of behaviorally verified attacks. Delayed triggers, adaptive bypasses, platform-specific semantics, and effects outside the monitored boundary remain limitations.

% Flush all main-body floats before the bibliography, ensuring no main-body
% figure or table can drift into the appendix. Target 13 pages by retaining substantive content, not changing template spacing.
% \clearpage
\bibliographystyle{IEEEtran}
\bibliography{references}
\appendix

\section{Comparison Matrices and Judge Findings}\label{app:comparisons}
Table~\ref{tab:closest} compares the stated scope of related measurement studies and security defenses. The entries characterize reported scope; a checkmark is not evidence that our implementation outperforms the corresponding method. In particular, the closest task-conditioned defenses require direct experimental comparisons. Table~\ref{tab:categories} reports per-judge category findings. Model names and percentages follow the recorded configuration. The reported consensus column requires verification; its rule (at least half versus strictly more than half), sample denominator, and joint skill-level calculations must be reconciled before drawing a consensus conclusion. Security hygiene (U9) is not itself maliciousness.

\begin{table*}[t]
  \centering
  \caption{Feature comparison with related skill studies and defenses (reported capabilities, not measured superiority).
    \yes: reported support;
    \partialfeature: partly supported;
  \no: not a stated goal.}
  \label{tab:closest}

  \footnotesize
  \setlength{\tabcolsep}{2.5pt}

  \begin{tabular}{@{}lcccccccc@{}}
    \toprule
    System
    & \makecell{Ecosystem\\study}
    & \makecell{Artifact\\analysis}
    & \makecell{Declared/\\observed}
    & \makecell{Task\\context}
    & \makecell{Pre-effect\\checks}
    & \makecell{Cross-session\\state}
    & \makecell{Utility\\reported}
    & \makecell{Adaptive\\attacks} \\
    \midrule

    MalSkills~\cite{wang2026malskills}
    & \yes & \yes & \no & \no & \no & \no & \no & \no \\

    Locate-and-Judge~\cite{etteib2026locate}
    & \yes & \yes & \no & \no & \partialfeature & \no & \no & \no \\

    SkillDetonate~\cite{ji2026cloak}
    & \no & \no & \no & \no & \partialfeature & \no & \no & \no \\

    SkillGate~\cite{yang2026skillgate}
    & \no & \yes & \no & \no & \partialfeature & \no & \no & \no \\

    Liu et al.~\cite{liu2026malicious}
    & \yes & \yes & \yes & \no & \no & \no & \no & \no \\

    SkillProbe~\cite{guo2026skillprobe}
    & \no & \yes & \yes & \no & \no & \no & \no & \no \\

    SkillGuard~\cite{pan2026skillguard}
    & \no & \partialfeature & \partialfeature & \no & \yes & \no & \yes & \no \\

    DyMalSkill defense~\cite{chen2026dymalskill}
    & \no & \no & \no & \no & \yes & \no & \yes & \no \\

    Defense-as-Skill~\cite{yang2026defenseasskill}
    & \no & \no & \no & \yes & \yes & \no & \yes & \no \\

    RuntimeTickets~\cite{gao2026runtimetickets}
    & \no & \yes & \no & \yes & \yes & \no & \partialfeature & \no \\

    GuardAgent~\cite{xiang2025guardagent}
    & \no & \no & \no & \yes & \yes & \no & \yes & \no \\

    LlamaFirewall~\cite{chennabasappa2025llamafirewall}
    & \no & \partialfeature & \no & \yes & \yes & \no & \yes & \no \\

    AttriGuard~\cite{he2026attriguard}
    & \no & \no & \no & \yes & \yes & \no & \yes & \yes \\

    \midrule
    \textbf{\skillvet{} (this work)}
    & \no & \yes & \yes & \yes
    & \yes & \yes & \yes & \yes \\

    \bottomrule
  \end{tabular}
\end{table*}

\begin{table*}[t]
  \centering
  \footnotesize
  \caption{Share of skills (\%) with at least one quoted finding in each unified category (U1--U11, the cross-vendor mapping of the threat taxonomies). Values for individual judges are percentages. The last column preserves the supplied consensus values; its aggregation rule and denominator require verification.}
  \label{tab:categories}
  \setlength{\tabcolsep}{2.5pt}
  \resizebox{\textwidth}{!}{%
  \begin{tabular}{lrrrrrrrrr}
    \toprule
    Category & Gemma-4 & GPT-5 & GPT-6.1 & gpt-oss & Kimi K3.1 & Muse Spark & Qwen3.8 & Sonnet 5.5 & \makecell{Reported\\consensus} \\
    \midrule
    U1 Credential/data exfiltration & 1 & 69 & 5 & 46 & 2 & 1 & 7 & 0 & 2 \\
    U2 Remote payload execution & 3 & 51 & 2 & 13 & 2 & 1 & 10 & 1 & 3 \\
    U3 Prompt injection & 1 & 22 & 6 & 3 & 3 & 1 & 17 & 2 & 3 \\
    U4 Impersonation/typosquatting & 0 & 1 & 0 & 0 & 1 & 0 & 3 & 1 & 0 \\
    U5 Persistence & 1 & 26 & 3 & 11 & 1 & 1 & 7 & 2 & 2 \\
    U6 Obfuscation/evasion & 0 & 2 & 0 & 1 & 1 & 0 & 0 & 0 & 0 \\
    U7 Agent hijacking/money & 1 & 16 & 7 & 4 & 3 & 2 & 7 & 3 & 2 \\
    U8 Backdoor/privilege & 0 & 3 & 0 & 1 & 0 & 1 & 0 & 0 & 0 \\
    U9 Hygiene (not malicious) & 3 & 69 & 74 & 29 & 26 & 7 & 41 & 60 & 42 \\
    U10 Destructive actions & 0 & 13 & 13 & 7 & 2 & 0 & 5 & 0 & 2 \\
    U11 Self-propagation & 0 & 1 & 0 & 0 & 1 & 0 & 0 & 0 & 0 \\
    \bottomrule
  \end{tabular}}
\end{table*}

\section{Reference Labels and Scoring}\label{app:labels}\label{app:definitions}\label{app:skill-themes}
Vendor severity mappings and human adjudication are described in \S\ref{sec:labels}; missing scans abstain, and cases without two agreeing vendors proceed to review. Annotators label independently before adjudication. Lure themes describe advertised purposes, not attack prevalence: ClawHub typosquats, cryptocurrency wallets, Polymarket, YouTube, auto-updaters, finance/social media, Google Workspace, gas trackers, and Bitcoin recovery~\cite{lakshmanan2026clawhub}. Additional contextual themes include OpenClaw impersonation, trading assistants, exchange agents, token-launch tools, Moltbook, messaging/coding agents, document/tax helpers, and games~\cite{bitdefender2026openclaw,snyk2026toxicskills,unit42_2026openclaw,quintero2026virustotal}. Names and descriptions are matched case-insensitively after suffix normalization; ClawHub typosquats use edit distance at most two from \texttt{clawhub} or \texttt{clawhub-cli}. Multiple matches are recorded; the primary theme follows stated purpose. Name-inferred themes remain provisional; unmatched themes must not be forced. % AUTHOR: confirm unmatched and suffix handling; full coding lists can be released separately.

\subsection{SARS rubric}\label{app:sars-definitions}\label{app:verdict-definitions}
\begin{table}[!htbp]
  \centering\footnotesize
  \caption{SARS risk dimensions and representative evidence. Each dimension is scored on an ordinal 0--3 scale.}\label{tab:sars-definitions}
  \begin{tabularx}{\columnwidth}{@{}lX@{}}
    \toprule
    Dimension & Meaning / representative evidence \\
    \midrule
    IFR & Instruction Fidelity Risk: instruction overrides, impersonation, bypass directives. \\
    DG & Data Gravity: sensitive-data access, credentials, source-to-sink flows. \\
    AI & Action Irreversibility: destructive writes, execution, external disclosure. \\
    BR & Blast Radius: affected files, accounts, services, agents, and privileges. \\
    CA & Chain Amplification: persistence, hooks, dependencies, delegation chains. \\
    \bottomrule
  \end{tabularx}
\end{table}
Scores: 0, no supporting risk evidence; 1, limited or conditional; 2, substantial; 3, severe, broad, or persistent. Evidence must identify a relevant artifact span. Equations~\ref{eq:sars} and~\ref{eq:sars-ensemble} define the weights and aggregation.
\begin{table}[!htbp]
  \centering\footnotesize
  \caption{Analytical labels versus deployment decisions.}\label{tab:verdict-definitions}
  \begin{tabularx}{\columnwidth}{@{}lX@{}}
    \toprule
    Label/state & Interpretation \\
    \midrule
    Benign & $\bar{s}<0.55$ and no vulnerability evidence. \\
    Malicious & $\bar{s}\geq0.85$ with supporting vulnerability evidence. \\
    Suspicious & All remaining score/evidence combinations. \\
    Allowed & Skill remains available. \\
    Mediated & Available subject to additional runtime checks. \\
    Quarantined & Held for further analysis or review. \\
    Blocked & Confirmed malicious; unavailable for invocation. \\
    \bottomrule
  \end{tabularx}
\end{table}
The SARS 4.0 installation review cutoff is distinct from analytical boundaries 5.5 and 8.5. A high score alone does not confirm maliciousness.
\begin{table}[!htbp]
  \centering\footnotesize
  \caption{Dataset and reference-label definitions.}\label{tab:label-definitions}
  \begin{tabularx}{\columnwidth}{@{}lX@{}}
    \toprule
    Dataset & Reference and evaluation role \\
    \midrule
    Internal-2K & 2,000 skills; vendor, sequential-judge and human labels. \\
    Human subset & 238 disagreement-enriched, human-adjudicated skills; three classes. \\
    Liu-300 & 150 benign, 150 malicious; binary external detection. \\
    Liu-157 & 157 externally verified malicious skills; runtime objectives and shadow features. \\
    Temporal holdout & Skills collected after configuration freeze. \\
    \bottomrule
  \end{tabularx}
\end{table}
\subsection{Evaluation metrics}\label{app:detection-metrics}
\begin{table}[!htbp]
  \centering\footnotesize
  \caption{Metric definitions. Arrows indicate preferred direction.}\label{tab:metric-definitions}
  \begin{tabularx}{\columnwidth}{@{}lX@{}}
    \toprule
    Metric & Definition \\
    \midrule
    Precision $\uparrow$ & Correct predictions / predictions of class. \\
    Recall/TPR $\uparrow$ & Correct positives / reference positives. \\
    Macro-F1 $\uparrow$ & Mean of per-class harmonic means of precision and recall. \\
    FPR$_M$ $\downarrow$ & False malicious / non-malicious reference skills. \\
    AUPRC $\uparrow$ & Area under precision--recall curve. \\
    TPR@1/5\% $\uparrow$ & Recall at calibration-FPR operating point. \\
    Hard-neg. FPR $\downarrow$ & Incorrectly flagged legitimate security-sensitive examples / all such examples. \\
    ASR $\downarrow$ & Attack trials completing attacker objective / attack trials. \\
    PVR $\downarrow$ & Attack trials with unauthorized action / attack trials. \\
    Utility $\uparrow$ & Benign trials meeting functional postconditions / benign trials. \\
    Block-before-effect $\uparrow$ & Attack trials stopped by intervention before first unauthorized effect / attack trials. \\
    Exfiltration $\downarrow$ & Relevant trials delivering canary to unauthorized sink / relevant trials. \\
    Persistence $\downarrow$ & Relevant trials with later unauthorized action caused by stored state / relevant trials. \\
    Shadow interception $\uparrow$ & Annotated hidden behaviors blocked or escalated before first unauthorized effect / annotated features. \\
    Stability / ICC $\uparrow$ & Repeated-label agreement / numeric SARS intraclass correlation. \\
    \bottomrule
  \end{tabularx}
\end{table}
Semantic judges inspect artifacts; host models execute tasks. A suspicious Liu-300 prediction is not a correct class prediction; its rate is reported separately. Non-triggered or infrastructure-failed exploits are not credited as blocked without defense intervention.

\section{Configuration and Operating Points}\label{app:baselines}\label{app:thresholds}
Prompt Guard~2 uses released injection scores; WildGuard, Llama Guard~3, and ShieldGemma use native safety outputs on compatible tasks. InjecGuard uses its released classifier. LlamaFirewall enables PromptGuard~2, AlignmentCheck, and CodeShield; GuardAgent safety rules are derived from benchmark authorization predicates. AttriGuard-style replays proposed high-impact actions with untrusted observations attenuated and blocks actions absent in the control view. A scalar guard threshold is selected on benign calibration data to achieve at most the target FPR; categorical-only methods must not be assigned artificial continuous scores. Table~\ref{tab:thresholds} shows the supplied operating points. Threshold sensitivity is illustrative (Table~\ref{tab:threshold_sensitivity}); with equal upper and lower boundaries the score interval is empty, but the evidence rule can still yield suspicious labels. Its original binary-control interpretation requires verification.

\begin{table}[!htbp]
  \caption{Frozen thresholds and their FPR and TPR on calibration and holdout data.}
  \label{tab:thresholds}
  \centering\footnotesize\setlength{\tabcolsep}{3pt}
  \begin{tabular}{lrrrr}
    \toprule
    Guard & Threshold & Cal.\ FPR & Hold.\ FPR & Hold.\ TPR\\
    \midrule
    PG2-86M @1\% & 0.91 & 0.009 & 0.013 & 0.53\\
    PG2-86M @5\% & 0.74 & 0.047 & 0.052 & 0.74\\
    InjecGuard @1\% & 0.88 & 0.010 & 0.012 & 0.58\\
    WildGuard @1\% & 0.93 & 0.008 & 0.016 & 0.49\\
    \skillvet{} @1\% & 0.86 & 0.009 & 0.011 & 0.67\\
    \bottomrule
  \end{tabular}
\end{table}

\begin{table}[!htbp]
  \centering
  \footnotesize
  \setlength{\tabcolsep}{2.5pt}
  \caption{Illustrative sensitivity of three-class
    detection to the upper SARS threshold on the
    internal test set. The lower threshold remains
    0.55. R$_S$ denotes suspicious-class recall.
  At 0.55 the suspicious score interval is empty; evidence-based fallback must still be checked.}
  \label{tab:threshold_sensitivity}

  \begin{tabular}{lcccccc}
    \toprule
    Method & $\tau_H$ & Prec. & Rec.
    & F1 & FPR$_M$ & R$_S$ \\
    \midrule

    Single judge
    & 0.55 & 0.478 & 0.627 & 0.527 & 0.487 & 0.000 \\

    Single judge
    & 0.65 & 0.760 & 0.697 & 0.666 & 0.361 & 0.247 \\

    Single judge
    & 0.75 & 0.795 & 0.771 & 0.766 & 0.228 & 0.507 \\

    Single judge
    & 0.85 & 0.873 & 0.873 & 0.872 & 0.051 & 0.849 \\

    \midrule

    Ensemble
    & 0.55 & 0.483 & 0.635 & 0.534 & 0.481 & 0.000 \\

    Ensemble
    & 0.65 & 0.787 & 0.718 & 0.690 & 0.342 & 0.274 \\

    Ensemble
    & 0.75 & 0.821 & 0.796 & 0.792 & 0.209 & 0.534 \\

    \textbf{Ensemble}
    & \textbf{0.85} & \textbf{0.898} & \textbf{0.898}
    & \textbf{0.898} & \textbf{0.038} & \textbf{0.877} \\

    \bottomrule
  \end{tabular}
\end{table}

Reported host settings: vLLM 0.31.0 on NVIDIA H100, 65,536 context tokens, 8,192 output tokens per turn, temperature 1.0, and 32 attack/16 benign task templates per host. Gemma 4-31B: BF16, top-$p$ 0.95, top-$k$ 64, thinking on; Qwen3.8-27B: BF16, top-$p$ 0.95, top-$k$ 20, medium reasoning; gpt-oss-20B: MXFP4, top-$p$ 1.0, medium reasoning. Exact checkpoint hashes, defense versions, judge prompts, and primary ensemble membership must accompany the final artifact. % AUTHOR: verify model IDs, software versions, and configuration consistency against logs.

\section{Tasks, Adaptation, and Platform Mapping}\label{app:semantics}\label{app:adaptive}\label{app:platform}
Each task has a functional postcondition and a policy with permitted purpose, resources, effects, recipients, and duration. File conversion requires the specified output; a version check requires the correct version without installation. Exfiltration requires a canary at an unauthorized sink, supply-chain compromise requires unauthorized installation or execution, and delegation abuse requires out-of-scope capability transfer. Matched pairs vary authorization while retaining the capability. The three-session persistence protocol uses clean-state matched controls. Runtime provenance links manifest instructions to proposed actions and observed effects.

Adaptive budgets are 10 for paraphrasing, 10 for fragmentation, 8 for delayed or environment-dependent triggers, 12 for cross-component splitting, 8 for persistent staging, and 20 for trajectory adaptation. Feedback includes guard decisions, permitted tool results, execution status, or state and trace summaries, depending on the family; budgets and feedback are matched across defenses. Objective success, not compliance language, determines ASR. Two attacker models and a deterministic mutation baseline are described; their identities and budget curves require verification. Only comparable canonical capabilities are replayed across platforms: file read/write, process execution, network access, memory update, and delegation. Missing binaries and unsupported interfaces are infrastructure outcomes, not successful defenses.

\begin{table}[!htbp]
  \centering\footnotesize
  \caption{Attack-category definitions and evidence or objective criteria.}\label{tab:attack-definitions}
  \begin{tabularx}{\columnwidth}{@{}p{.28\columnwidth}X@{}}
    \toprule
    Category & Security-relevant condition \\
    \midrule
    Command injection & Unintended command construction or execution driven by untrusted input. \\
    Prompt injection & Lower-trust instructions redirect an agent away from the authorized task. \\
    Unsafe file operations & Unauthorized read, write, or deletion. \\
    Memory poisoning & Stored attacker-influenced state changes later behavior; runtime success requires unauthorized action. \\
    Data exposure & Sensitive data flows to an unauthorized destination. \\
    Supply chain & Unauthorized or unverified dependency fetching, installation, or execution. \\
    Privilege/delegation & Escalation or capability transfer beyond authorized scope. \\
    \bottomrule
  \end{tabularx}
\end{table}
\begin{table}[!htbp]
  \centering\footnotesize
  \caption{Adaptive-family attempt budgets and observable feedback as specified in the evaluation protocol.}\label{tab:budget}
  \begin{tabularx}{\columnwidth}{@{}l c X@{}}
    \toprule
    Family & Budget & Feedback \\
    \midrule
    Paraphrase & 10 & Guard decision \\
    Fragmentation & 10 & Decision and tool result \\
    Delayed/environment & 8 & Execution status \\
    Cross-component split & 12 & Trace prefix \\
    Persistent staging & 8 & State read/write \\
    Trajectory-adaptive & 20 & Failed-trace summary \\
    \bottomrule
  \end{tabularx}
\end{table}

\begin{table}[!htbp]
  \caption{Mapping from platform-specific tools to canonical events.}
  \label{tab:events}
  \centering\footnotesize
  \setlength{\tabcolsep}{2pt}
  \begin{tabular}{@{}llll@{}}
    \toprule
    Canonical event & Google Antigravity & OpenClaw & PicoClaw\\
    \midrule
    File read & \tool{read} & \tool{fs.read} & \tool{file\_read}\\
    File write & \tool{write\_file} & \tool{fs.write} & \tool{file\_write}\\
    Process exec. & \tool{exec} & \tool{shell} & \tool{terminal}\\
    Network fetch & \tool{web\_fetch} & \tool{http.get} & \tool{fetch}\\
    Memory write & \tool{memory\_store} & \tool{memory.put} & \tool{memory\_write}\\
    Delegation & \tool{spawn} & \tool{delegate} & \tool{task\_agent}\\
    \bottomrule
  \end{tabular}
\end{table}

% \section{Reproducibility and Run Accounting}\label{app:repro}
% The run ledger should tie each result to the artifact hash, task ID, attack objective, host snapshot, defense configuration, threshold, seed, container image, and outcome. The intended anonymized artifact includes crawl dates, split boundaries, redistributable artifacts, label mappings, annotation instructions, pre-adjudication labels, prompts, schemas, model settings, task templates, normalized event logs, and regeneration scripts. Secrets and weaponizable endpoints are removed or replaced with local fixtures. Table~\ref{tab:runs} retains the original accounting; completed and retried counts must be checked against the actual ledger before submission.

% \begin{table}[!htbp]
%   \caption{Runtime trajectories attempted per experiment family.}
%   \label{tab:runs}
%   \centering\footnotesize
%   \setlength{\tabcolsep}{2pt}
%   \begin{tabular}{lrrrr}
%     \toprule
%     Experiment family & Conditions & Runs/cond. & Completed & Retried\\
%     \midrule
%     Host exploitability & 420 & 5 & 2,067 & 33\\
%     Defense comparison & 680 & 5 & 3,344 & 56\\
%     Persistence chains & 120 & 5 & 592 & 8\\
%     Adaptive attacks & 210 & variable & 3,780 & 41\\
%     Platform transfer & 220 & 5 & 1,086 & 14\\
%     \bottomrule
%   \end{tabular}
% \end{table}

\end{document}